\documentclass[11pt,letterpaper]{article}
\usepackage[margin=1in]{geometry}
\usepackage[T1]{fontenc}
\usepackage{lmodern}
\usepackage{authblk}

\usepackage{amsmath,amsfonts,bm}

\def\eqref#1{equation~\ref{#1}}

\def\1{\bm{1}}

\DeclareMathAlphabet{\mathsfit}{\encodingdefault}{\sfdefault}{m}{sl}
\SetMathAlphabet{\mathsfit}{bold}{\encodingdefault}{\sfdefault}{bx}{n}

\newcommand{\E}{\mathbb{E}}

\newcommand{\Var}{\mathrm{Var}}

\DeclareMathOperator{\Tr}{Tr}

\usepackage{amsmath,amssymb,amsthm,mathtools,bm}
\usepackage[round]{natbib}
\renewcommand{\refname}{References}
\renewcommand{\bibsection}{\section*{\refname}}
\usepackage{booktabs}
\usepackage{csquotes}
\usepackage{enumitem}
\usepackage{array}
\usepackage{graphicx}
\makeatletter
\newcommand{\includesvg}[2][]{%
  \begingroup
  \filename@parse{#2}%
  \includegraphics[#1]{\filename@area\filename@base.png}%
  \endgroup
}
\makeatother
\usepackage{float}
\usepackage{subcaption}
\let\arxivincludegraphics\includegraphics
\newcommand{\arxivpanelgraphic}[2][]{%
  \arxivincludegraphics[#1,height=0.235\textheight,keepaspectratio]{#2}}
\AtBeginEnvironment{subfigure}{\let\includegraphics\arxivpanelgraphic}
\AtBeginEnvironment{table}{\setlength{\tabcolsep}{4pt}}
\AtBeginEnvironment{tabular}{\small}
\usepackage[section]{placeins}
\usepackage{xcolor}
\usepackage{url}
\usepackage[hypertexnames=false,hidelinks]{hyperref}
\usepackage{microtype}
\newtheorem{proposition}{Proposition}
\newtheorem{lemma}[proposition]{Lemma}

\theoremstyle{definition}

\theoremstyle{remark}
\newtheorem{remark}[proposition]{Remark}

\newcommand{\fm}{\mathrm{FM}}
\newcommand{\dsm}{\mathrm{DSM}}
\newcommand{\dd}{\,\mathrm{d}}
\newcommand{\norm}[1]{\left\lVert #1\right\rVert}
\newcommand{\inner}[2]{\left\langle #1,#2\right\rangle}

\newcommand{\vpf}{v_{\mathrm{pf}}}
\newcommand{\vFM}{v_{\mathrm{FM}}}
\newcommand{\pFM}{p_{\mathrm{FM}}}
\newcommand{\CDSM}{C_{\mathrm{DSM}}}
\newcommand{\CFM}{C_{\mathrm{FM}}}
\newcommand{\BFM}{B_{\mathrm{FM}}}
\newcommand{\safegraphic}[2][]{\includegraphics[#1]{#2}}
\title{A Bias-Variance Perspective on Diffusion Models and Flow Matching}

\author[1]{Riya Danait}
\author[2]{Renyuan Xu}
\author[1]{Rama Cont}
\affil[1]{Mathematical Institute, University of Oxford}
\affil[2]{Department of Management Science and Engineering, Stanford University}
\date{November 2026}
\hypersetup{
  pdftitle={A Bias-Variance Perspective on Diffusion Models and Flow Matching},
  pdfauthor={Rama Cont, Riya Danait, Renyuan Xu}
}
\hypersetup{
    colorlinks=true,
    linkcolor=red,     
    citecolor=blue,     
    urlcolor=blue       
}

\begin{document}
\maketitle

\begin{abstract}
Diffusion models and flow matching can differ both in the velocity fields they target and in how accurately these fields are estimated from finite data. We study these differences through a bias-variance analysis of estimated velocity fields. For variance-preserving denoising score matching (VP-DSM) and independent straight-line flow matching (FM) estimators, we measure squared error relative to a common probability-flow reference after aligning each field by its own marginal path arc length, which  removes discrepancies caused solely by differences in time parameterization.

To isolate the effect of finite training data, we analyze idealized empirical estimators and derive a risk expansion separating structural bias, estimation variance, and the interaction between population discrepancy and mean estimation error. We give sufficient conditions under which FM has lower risk at smaller sample sizes, while VP-DSM has lower risk at sufficiently large sample sizes.

To clarify the role of path choice, we establish that DSM and FM on the same VP path yield identical velocity fields. Posterior-covariance identities connect training noise to flow geometry and, under compact support and positive-time truncation, yield uniform well-posedness of the population and empirical flows. We also show that conditional label variance alone does not generally determine first-order estimation error. 

A controlled experiment illustrates this tradeoff: FM has lower error for smaller training sets, whereas VP-DSM has lower error for larger ones. Gaussian mixture diagnostics and regression experiments distinguish learning each method’s population field from approximating the common reference. We also report neural-network comparisons on MNIST and CIFAR-10.
\end{abstract}
\setcounter{tocdepth}{1}
\tableofcontents
\newpage
\section{Introduction}
Diffusion models and flow models are two of the most successful paradigms for high-dimensional generative modeling. Diffusion models, popularized by Denoising Diffusion Probabilistic Models (DDPMs) \citep{ho2020}, define a forward noising Markovian process and learn a reverse-time generative process. Their continuous-time formulation gives a reverse-time SDE and an associated \emph{probability-flow ODE} \citep{song2021}. These share the same marginals with the exact score, matching initialization, and a well-posed flow \citep{cont2026}.

Generating samples from diffusion models often requires many sequential neural network evaluations at the inference stage. Improved parameterizations, dedicated ODE solvers, and distillation have substantially reduced this cost \citep{song2021ddim,karras2022edm,lu2022dpmsolver,
salimans2022progressive,song2023}. This cost also motivates flow-based methods with paths designed for efficient sampling. Flow matching (FM) learns ODE velocities along prescribed interpolations \citep{lipman2023,tong2024cfm}. These include diffusion paths and alternatives based on straight-line couplings or optimal transport \citep{liu2022,pooladian2023multisample}.

Much work connects diffusion models and FM through unified probability-path formulations \citep{albergo2023,albergo2025stochastic}. Yet empirical comparisons favor different methods across settings \citep{lipman2023,esser2024}, and FM performance depends on path and coupling choices \citep{pooladian2023multisample,tong2024cfm}. Unified views alone do not explain when either method has lower statistical error or how interpolation affects their relative statistical error. We compare denoising score matching (DSM) for variance-preserving (VP) diffusion with independent straight-line FM through squared error relative  to a VP probability-flow reference. FM on the VP interpolant recovers this field at the population level. We therefore use straight-line FM to examine how changing the interpolation affects both the population velocity field and its estimation from finite data. Straight-line interpolation underlies rectified flow and has been a popular method in large-scale text-to-image generation \citep{liu2022,esser2024}. Other interpolations can retain {\it structural bias} relative to this reference even when sample size tends to infinity. After aligning the fields to remove differences caused solely by time parameterization, we distinguish errors that persist even with unlimited data from errors caused by finite training samples. We identify conditions under which FM has lower error at smaller sample sizes, whereas VP-DSM has lower error at sufficiently large sample sizes.

\paragraph{Related Work}
The statistical view builds on denoising score matching as score regression \citep{vincent2011,han2024score} and on continuous-time score models connecting diffusion training, reverse-time SDEs, and probability-flow ODEs \citep{song2021}. FM constructs training targets directly from conditional probability paths, without numerically solving an ODE during training~\citep{lipman2023}; coupling design can change both regression variance and trajectory geometry~\citep{pooladian2023multisample,yang2026stable}. Rectified flow \citep{liu2022} is a particularly simple instance that learns an ODE to follow straight-line couplings between endpoints and iteratively \enquote{straightens} trajectories via reflow. Stochastic interpolants provide a common framework for constructing diffusion and flow models from prescribed marginal paths \citep{albergo2023}. This common probability-path viewpoint motivates
Proposition~\ref{prop:vp-path-equivalence}, which makes the
DSM--FM equivalence explicit for our empirical
estimators on the VP path. This perspective also links naturally to the Schr\"odinger bridge problem 
which can be viewed as selecting an endpoint-constrained path measure relative to a reference diffusion~\citep{debortoli2021}. Gaussian mixture diagnostics provide complementary settings for diffusion dynamics and guidance~\citep{gatmiry2024,wu2024,li2025}.
\citet{cont2026} gives conditions under which the probability-flow ODE is well posed and reproduces the diffusion marginals, providing the setting for our covariance--Jacobian identities and uniform flow bounds. \citet{deveney2025} bound the Wasserstein distance between
approximate ODE and SDE sampling distributions in terms of PDE residuals, complementing our analysis of
common-reference field risk.

\paragraph{Contributions.} Our main contribution is a finite-sample risk expansion for VP-DSM and independent straight-line FM, after aligning each fitted field by its own marginal path arc length (Proposition \ref{thm:vp-fm-crossover}). The expansion separates structural bias, estimation variance, and the interaction between population discrepancy and mean estimation error. It gives sufficient conditions under which FM has lower reference risk at smaller sample sizes, whereas VP-DSM has lower reference risk at sufficiently large sample sizes.  A compactly supported atomic experiment provides numerical evidence for this crossover and its leading order prediction. For unrestricted empirical estimators,  DSM and FM yield identical velocity fields on the same VP path (Proposition~\ref{prop:vp-path-equivalence}), clarifying the role of interpolation choice.mTo relate variability in the training targets to the sampling dynamics, we connect conditional label covariance to spatial velocity Jacobians (Proposition~\ref{prop:label-covariance-jacobians}). These identities provide regularity bounds that establish uniform well-posedness of the population and empirical flows under compact support and positive-time truncation (Lemma~\ref{lem:uniform-truncated-flows}). Finally, Gaussian mixture calculations isolate distinct sources of conditional label noise, while neural experiments on MNIST and CIFAR-10 compare common reference field risk across training set sizes under fixed training budgets.

\section{Setup and time alignment}
\label{main:sec:setup}

We compare denoising score matching (DSM) for variance-preserving
(VP) diffusion with flow matching (FM), for which we choose straight-line interpolation between independent data and Gaussian noise. We use VP diffusion because it provides the continuous-time formulation of the
widely used denoising diffusion probabilistic models (DDPMs) \citep{ho2020,song2021}. To prepare for the finite-sample comparison in  Section~\ref{main:sec:labelvariance}, in this section we specify the velocity field each method learns, distinguish training noise from estimation error, and align the fields to remove discrepancies caused solely by time parameterization.

Fix $0<T<1$, a data law $p_0$ supported on a compact set
$S\subset\mathbb R^d$, and a smooth positive schedule $\beta$ on $[0,T]$.
We consider the following  VP process:
$\dd X_t=-\frac12\beta(t)X_t\dd t+\sqrt{\beta(t)}\dd W_t$,
where $W$ is standard $d$-dimensional Brownian motion.
Write $\alpha(t)=\exp(-\frac12\int_0^t\beta(r)\dd r)$ and
$\sigma(t)^2=1-\alpha(t)^2$.

At each fixed time, the VP marginal and the FM interpolant can be represented using independent $X_0\sim p_0$ and $Z\sim\mathcal N(0,I_d)$ as
\begin{eqnarray}
X_t=\alpha(t)X_0+\sigma(t)Z,
\qquad \bar X_t=(1-t)X_0+tZ.    \label{main:eq:path-population-families}
\end{eqnarray}
DSM learns the score by predicting $-Z/\sigma(t)$ from $X_t$.
FM learns the velocity by predicting $Z-X_0=d\bar X_t/dt$ from $\bar X_t$.
At each $t\in(0,T]$, the mean-squared errors are
\begin{eqnarray}
\begin{aligned}
     \label{eq:time-margin-loss}
    \ell_{\mathrm{DSM},t}(f)
  &=\mathbb E\left\|f(t,X_t)+{Z}/{\sigma(t)}\right\|^2,\\
\ell_{\mathrm{FM},t}(g)
  &=\mathbb E\left\|g(t,\bar X_t)-(Z-X_0)\right\|^2.
\end{aligned}
\end{eqnarray}
Here the expectation is over $(X_0,Z)$. The population minimizers are the
corresponding conditional means:
\begin{equation}
\begin{aligned}
s(t,x)&=\mathbb E\left[-{Z}/{\sigma(t)}\,\middle|\,X_t=x\right],\\
v_{\mathrm{FM}}(t,x)&=\mathbb E[Z-X_0\mid\bar X_t=x].
\end{aligned}\label{eq:population-targets}
\end{equation}
Here $s(t,x)=\nabla_x\log p_t(x)$, where $p_t$ is the marginal density of the
VP process.

The empirical counterpart $\widehat s_N(t,\cdot)$ of $s$ is obtained as
\begin{equation}\label{eq:empirical-dsm}
\widehat s_N(t,\cdot)\in{\rm arg}\min_{f}\sum_{i=1}^N
 \mathbb E_Z
\left\|f\bigl(\alpha(t)X_i+\sigma(t)Z\bigr) +\frac{Z}{\sigma(t)}\right\|^2
\end{equation}
where $X_i\overset{\mathrm{iid}}{\sim}p_0$ and $Z\sim\mathcal N(0,I_d)$ is independent of the sample. Similarly, the empirical counterpart 
$\widehat v_{\mathrm{FM},N}(t,\cdot)$ of $v_{\mathrm{FM}}$ is obtained as the continuous  minimizer in
\begin{equation}
\min_{f}\sum_{i=1}^N
 \mathbb E_Z
\left\|f\bigl((1-t)X_i+tZ\bigr)-(Z-X_i)\right\|^2.
\label{eq:empirical-fm}
\end{equation}
Diffusion sampling reverses the SDE using the score. With the exact score and initialization from $p_T$, the associated ODE shares the sampler's marginal law $p_t$ \citep{song2021}. Since FM directly learns an ODE velocity, we use this ODE representation to compare the two methods. For the population score $s$ and its empirical estimate $\widehat s_N$ in (\ref{eq:empirical-dsm}), the corresponding VP probability flow velocities are
\begin{eqnarray}
     \vpf(t,x)=-\frac{\beta(t)}2\bigl(x+s(t,x)\bigr),\\
 \widehat v_{\mathrm{VP},N}(t,x)
 =-\frac{\beta(t)}2\bigl(x+\widehat s_N(t,x)\bigr).
 \label{main:eq:comparison-velocity}
\end{eqnarray}
For simulation, we integrate the learned velocity backward in time: $\frac{dY_t}{dt}=\widehat v_{M,N}(t,Y_t)$ for $M = \mathrm{VP},\mathrm{FM}$. To reproduce the empirical marginal path, we initialize
$Y_T\sim\widehat p_{M,N}(T,\cdot)$, where
$\widehat p_{M,N}$ is the marginal density obtained by replacing
$p_0$ with the empirical clean-data law.
Table \ref{tab:risk-terminology} summarizes the terminology and notation.
\subsection{Training noise and structural bias}
\label{main:sec:training-tradeoff}

\begin{figure}[H]
    \centering
    \includegraphics[width=0.8\linewidth]{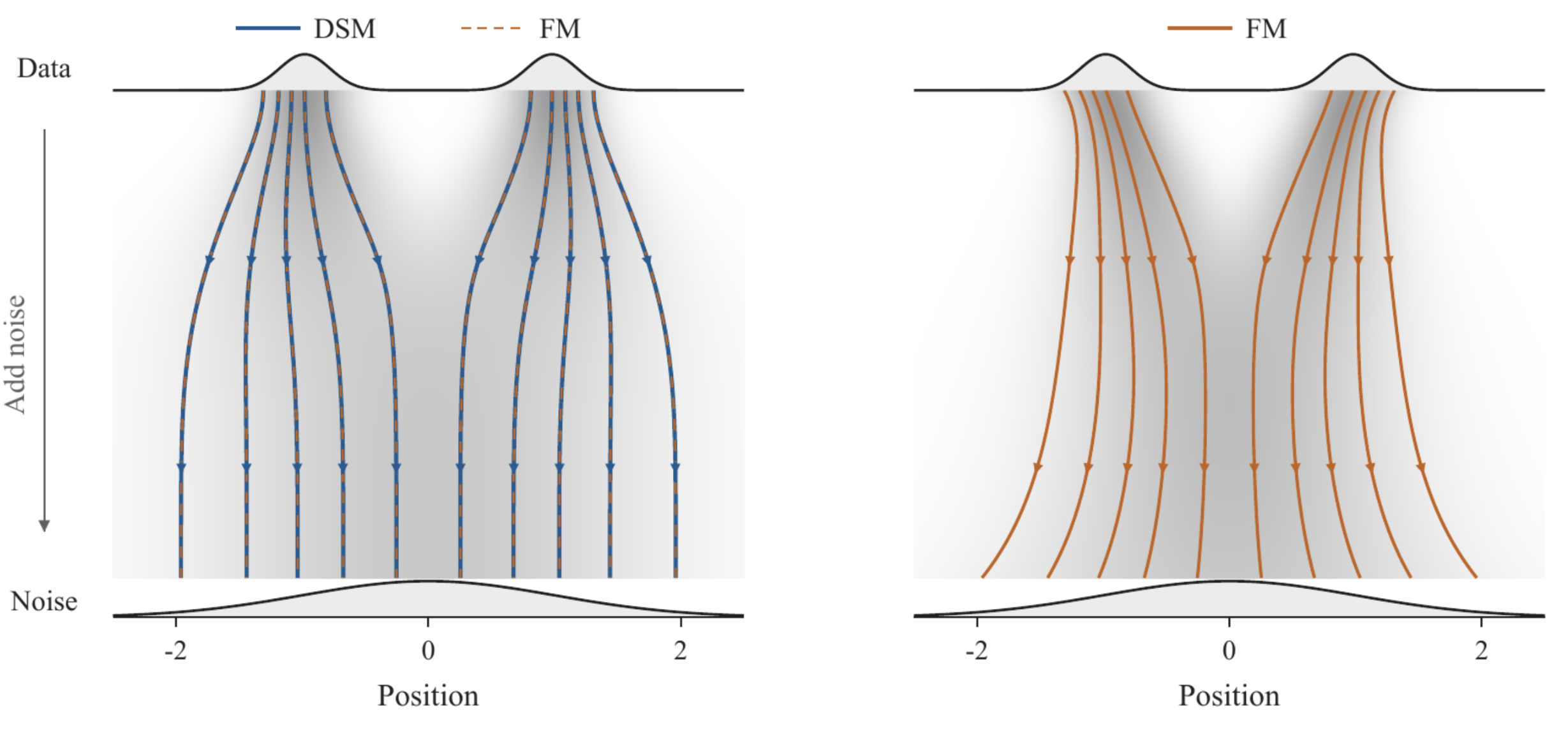}
    \caption{{\bf Left}: DSM and FM on the VP path. {\bf Right}: Flow from straight-line FM.}
    \label{fig:vp-fm-paths}
\end{figure}

\paragraph{Dependence on the probability path.}
We compare DSM for VP diffusion with FM using linear interpolation
between independent data and Gaussian noise, a common choice in FM
\citep{lipman2023,liu2022}.
Its explicit, time-independent pairwise velocity target, $Z-X_0$, makes it a simple setting for studying how path choice affects structural bias and finite-sample estimation error.
Figure~\ref{fig:vp-fm-paths} illustrates why the path matters:
DSM and FM recover the same probability-flow ODE field on the VP interpolant (left),
whereas FM with linear interpolation can produce a different flow (right).

\begin{proposition}[Equivalence on the VP path]
\label{prop:vp-path-equivalence}\
Let $\widehat v_{\mathrm{FM(VP)},N}$ denote the continuous 
minimizer of
\[
\sum_{i=1}^{N}
\mathbb E_Z\left[
\left\|
g\bigl(\alpha(t)X_i+\sigma(t)Z\bigr)
-\bigl(\alpha'(t)X_i+\sigma'(t)Z\bigr)
\right\|^2
\right]
\]
using the same empirical clean-data law as $\widehat s_N$ in (\ref{eq:empirical-dsm}).
\begin{equation*}
\widehat v_{\mathrm{FM(VP)},N}(t,x)
=-\frac{\beta(t)}{2}\bigl(x+\widehat s_N(t,x)\bigr)
=\widehat v_{\mathrm{VP},N}(t,x).
\end{equation*}
The population minimizer is $v_{\mathrm{pf}}$.
\end{proposition}

\begin{proof}
Using $\alpha'=-\beta\alpha/2,\ \sigma'=\beta\alpha^2/(2\sigma)$ and $\alpha(t)^2+\sigma(t)^2=1$,
\begin{equation*}
\alpha'(t)X_0+\sigma'(t)Z
=
-\frac{\beta(t)}{2}
\left(X_t-\frac{Z}{\sigma(t)}\right).
\end{equation*}
By squared-loss projection, taking conditional means given
$X_t=x$ under the empirical clean-data law yields $\widehat v_{\mathrm{FM(VP)},N}(t,x)
=\widehat v_{\mathrm{VP},N}(t,x)$. The same calculation under $p_0$ gives the population velocity
$v_{\mathrm{pf}}$.
\end{proof}

\paragraph{Training noise.}
We first separate the minimum population training loss from estimation error. We evaluate losses on $[\varepsilon,T]$, with $0<\varepsilon<T$, stopping reverse-time sampling before $t=0$, where the score may become singular. Population minimizers $s$ and $\vFM$ can have positive loss, as different training pairs can produce the same state but different targets. Weighting DSM by $\beta(t)^2/4$ to express errors in velocity units, define
\begin{equation}
\begin{aligned}
\CDSM
&=\int_\varepsilon^T \frac{\beta(t)^2}{4}\,
  \ell_{\mathrm{DSM},t}(s)\dd t\\
&=\int_\varepsilon^T \frac{\beta(t)^2}{4}\,
  \E\operatorname{tr}\operatorname{Cov}
  \!\left(-\frac{Z}{\sigma(t)}\,\middle|\,X_t\right)\dd t,\\
\CFM
&=\int_\varepsilon^T
  \ell_{\mathrm{FM},t}(\vFM)\dd t\\
&=\int_\varepsilon^T
  \E\operatorname{tr}\operatorname{Cov}
  (Z-X_0\mid\bar X_t)\dd t.
\end{aligned}
\label{main:eq:training-label-variance}
\end{equation}
Expectations in (\ref{main:eq:training-label-variance}) are under the population law of $(X_0,Z)$. For a fixed training sample, averaging over an independent pair $(X_0,Z)$ gives the population loss decompositions
\begin{equation}
\begin{aligned}
 \mathcal L_{\dsm}(\widehat s_N)
 &:=\int_\varepsilon^T\frac{\beta(t)^2}{4}
           \ell_{\mathrm{DSM},t}(\widehat s_N)\dd t\\
 =\CDSM+&\int_\varepsilon^T
   \E\|\widehat v_{\mathrm{VP},N}(t,X_t)
          -\vpf(t,X_t)\|^2\dd t,\\
 \mathcal L_{\fm}(\widehat v_{\mathrm{FM},N})
 &:=\int_\varepsilon^T
           \ell_{\mathrm{FM},t}(\widehat v_{\mathrm{FM},N})\dd t\\
 =\CFM+&\int_\varepsilon^T
   \E\|\widehat v_{\mathrm{FM},N}(t,\bar X_t)
          -\vFM(t,\bar X_t)\|^2\dd t.
\end{aligned}
\label{main:eq:native-loss-decompositions}
\end{equation}
In (\ref{main:eq:native-loss-decompositions}), the constants
are the minimum losses, while the second terms measure
errors in the fitted velocities.

\paragraph{Conditional covariance and field geometry.}
The next proposition links the conditional covariances in
(\ref{main:eq:training-label-variance}) to velocity derivatives
via Gaussian conditioning
\citep[Prop.~5.3, equation~(26)]{cont2026}.
Lemma~\ref{lem:uniform-truncated-flows} uses these identities
to verify that the population and empirical sampling ODEs
follow their respective marginal distributions.

\begin{proposition}[Label covariance and spatial Jacobians]
\label{prop:label-covariance-jacobians}
Define the velocity labels
\begin{equation}
U_{\mathrm{VP},t}
=-\frac{\beta(t)}{2}
\left(X_t-\frac{Z}{\sigma(t)}\right),
\qquad
U_{\mathrm{FM},t}=Z-X_0,
\end{equation}
and their conditional covariance matrices
\begin{eqnarray}
\Gamma_{\mathrm{VP}}(t,x)
=\operatorname{Cov}(U_{\mathrm{VP},t}\mid X_t=x),
\label{eq:vp-label-covariance}\\
\Gamma_{\mathrm{FM}}(t,x)
=\operatorname{Cov}(U_{\mathrm{FM},t}\mid\bar X_t=x).
\label{eq:fm-label-covariance}
\end{eqnarray}
Then
\begin{align}
\label{eq:vp-label-jacobian}
\nabla_x v_{\mathrm{pf}}(t,x)
&=\frac{\beta(t)\alpha(t)^2}{2\sigma(t)^2}I_d
-\frac{2}{\beta(t)}\Gamma_{\mathrm{VP}}(t,x),\\
\label{eq:fm-label-jacobian}
\nabla_x v_{\mathrm{FM}}(t,x)
&=\frac{1}{t}I_d
-\frac{1-t}{t}\Gamma_{\mathrm{FM}}(t,x).
\end{align}
The same identities hold when the population clean-data law is
replaced by any probability law supported on $S$, including its
empirical distribution.
\end{proposition}
See Appendix~\ref{sec:vp-fm-crossover}.
By (\ref{eq:vp-label-covariance})--(\ref{eq:fm-label-covariance}),
the integrands in (\ref{main:eq:training-label-variance}) are
$\E\operatorname{tr}\Gamma_{\mathrm{VP}}(t,X_t)$ and
$\E\operatorname{tr}\Gamma_{\mathrm{FM}}(t,\bar X_t)$,
respectively.

\paragraph{From label variance to estimation error.}
Equations~(\ref{eq:vp-label-covariance})--(\ref{eq:fm-label-covariance})
describe target variability at a fixed time and state.
The error terms in (\ref{main:eq:native-loss-decompositions})
instead concern estimation from finite data.
A separate least-squares example illustrates how target
variability can contribute to estimation error. For a regression pair $(X,Y)$, let $v(x)=\E[Y\mid X=x]$ lie in the
span of $r$ fixed features $\phi(x)$, normalized by
$\E[\phi(X)\phi(X)^\top]=I_r$. Let $\widehat v_N$ be least squares
based on $N$ iid copies. Under the finite-moment and mean-square
linearization assumptions of
Proposition~\ref{prop:linear-estimation-coefficient}
in Appendix~\ref{app:label-noise},
\begin{equation}
\E\|\hat v_N(X)-v(X)\|^2
\hskip-2mm =\frac{\E[\|Y-v(X)\|^2\|\phi(X)\|^2]}{N}+o(\frac{1}{N}),
 \label{main:eq:label-noise-estimation}
\end{equation}
where the left side averages over training and an independent test
input from the same law. If the conditional label variance
$\E[\|Y-v(X)\|^2\mid X]$ is constant, the numerator reduces to
$r\,\E\|Y-v(X)\|^2$.

\paragraph{Comparison with the VP reference.}
(\ref{main:eq:native-loss-decompositions}) measures
error relative to each method's own population velocity. To compare the methods against the common reference $\vpf$,
we evaluate the DSM loss at $s$ and the FM loss at $\vpf$:
\begin{equation}
\label{main:eq:reference-loss-decompositions}
\begin{aligned}
 \mathcal L_{\dsm}(s)
 &=\underbrace{\CDSM}_{\text{label variance}}
   +\underbrace{0}_{\text{structural bias}},\\
 \mathcal L_{\fm}(\vpf)
 &=\underbrace{\CFM}_{\substack{\text{label}\\  \text{variance}}}+\underbrace{\int_\varepsilon^T
     \E\|\vFM(t,\bar X_t)-\vpf(t,\bar X_t)\|^2\dd t}
     _{\text{structural bias}}.
\end{aligned}
\end{equation}
The additional FM term is the structural bias in native time. An ordering of the label variances alone does not determine the ordering of the fitted estimators' reference risks. As these identities concern population training losses, we define the common reference risk of the fitted estimators next.

\subsection{Time alignment and reference risk}

\label{main:sec:path-comparison}

Two models can follow the same sequence of distributions at different
speeds. The discrepancy in~(\ref{main:eq:reference-loss-decompositions})
compares velocities at equal numerical times, so it can be positive
even in this case. To remove differences caused solely by a time change, we compare equal fractions of total arc length and
express both velocities with respect to this common time.
Training remains unchanged.

For a native marginal density $p_r$ and its velocity $v(r,x)$,
we denote $r\in[\varepsilon,T]$ for native time and $t\in[0,1]$ for
aligned time. Define the speed and arc length by
\begin{eqnarray}
\begin{aligned}
a(r)&=\left(\int\|v(r,x)\|^2p_r(x)\dd x\right)^{1/2},\\
 \ell(r)&={\displaystyle\int_\varepsilon^r a(u)\dd u}\;\Big/\;
 {\displaystyle\int_\varepsilon^T a(u)\dd u}.
\end{aligned}
\label{main:eq:arc-flow}
\end{eqnarray}
\(a(r)=\|v(r,\cdot)\|_{L^2(p_r)}\) coincides with the Wasserstein \(W_2\)-metric derivative \(|\dot p_r|_{W_2}\), while \(\ell(r)\) is the normalized Wasserstein arc-length parametrization \cite{AmbrosioGradientFlows2008}.
With $\tau=\ell^{-1}$, the velocity in aligned time is
\begin{equation}
 V(t,x)=\tau'(t)\,v(\tau(t),x).
 \label{main:eq:raw-flow}
\end{equation}
The multiplier $\tau'(t)$ is essential: matching time indices alone
does not match velocity units. Apply these definitions separately to
$(p_r,\vpf)$ and $(p_{\mathrm{FM}}(r),\vFM)$, obtaining
$V_{\mathrm{pf}}$ and $V_{\mathrm{FM}}$, respectively. Here
$p_{\mathrm{FM}}(r)$ is the density of $\bar X_r$ in
(\ref{main:eq:path-population-families}). Likewise,
$\widehat V_{\mathrm{VP},N}$ and $\widehat V_{\mathrm{FM},N}$
are the aligned versions of the estimated velocities, using their
own Gaussian-mixture marginal densities obtained by replacing the
law of $X_0$ by the empirical distribution of $X_1,\ldots,X_N$.
Each fitted field is therefore aligned using its own empirical marginal path.
Lemma~\ref{lem:aligned-path-regularity} establishes positive speeds
and well-defined inverse clocks under our assumptions.

We choose evaluation laws $q_t$, indexed by aligned time and fixed
independently of the training sample. The main experiment uses the
population FM marginal at its aligned time. Assume
$\int_0^1\int e^{c\|x\|^2}q_t(\dd x)\dd t<\infty$
for some $c>0$; this includes the population FM choice as well as evaluation laws supported on a common compact set. Define
\begin{equation}
 \|h\|^2=\|h\|_{L^2(q)}^2
 =\int_0^1 \int \|h(t,x)\|^2q_t(dx)  \dd t.
 \label{main:eq:path-norm}
\end{equation}
Define the aligned \emph{population discrepancy} $\Delta$ and \emph{structural bias} $B$  by
\begin{eqnarray}
    \label{eq:bias}
    \Delta=V_{\mathrm{FM}}-V_{\mathrm{pf}},\qquad B=\|\Delta\|^2.
\end{eqnarray}
Let \(\mathbb{E}\) denote expectation over the training sample. We define below the {\it reference} risks as the expected squared errors of the aligned velocity estimates relative to \(V_{\mathrm{pf}}\); their exact bias–variance decompositions are:
\begin{equation}
\begin{aligned}
R_{\mathrm{VP}}(N)
 &:=\E\|\widehat V_{\mathrm{VP},N}-V_{\mathrm{pf}}\|^2 \\
 &=\underbrace{\|\E\widehat V_{\mathrm{VP},N}-V_{\mathrm{pf}}\|^2}
     _{\text{squared estimator bias}}
   +\underbrace{\E\|\widehat V_{\mathrm{VP},N}
       -\E\widehat V_{\mathrm{VP},N}\|^2}_{\text{estimator variance}},\\
 R_{\mathrm{FM}}(N)
 &:=\E\|\widehat V_{\mathrm{FM},N}-V_{\mathrm{pf}}\|^2 \\
 &=\underbrace{\|\Delta+\E\widehat V_{\mathrm{FM},N}-V_{\mathrm{FM}}\|^2}
     _{\text{squared total bias}}\\
   &+\underbrace{\E\|\widehat V_{\mathrm{FM},N}
       -\E\widehat V_{\mathrm{FM},N}\|^2}_{\text{estimator variance}}.
\end{aligned}
 \label{main:eq:path-risk}
\end{equation}
The FM total bias combines the population discrepancy $\Delta$
with the mean estimation error; they need not be orthogonal.
Proposition~\ref{thm:vp-fm-crossover} quantifies these terms as $N$ varies.
For a smooth increasing time change $h$ with $h'>0$ fixing $\varepsilon$ and $T$,
the native pair becomes $(p_{h(r)},h'(r)v(h(r),x))$.
Its normalized clock is $\ell\circ h$, whose inverse is
$h^{-1}\circ\tau$; the derivative factors therefore cancel in
(\ref{main:eq:raw-flow}). Thus $V$, $B$, and both comparison errors
are unchanged, with $q_t$ fixed in aligned time. In particular,
native pairs differing only by such a clock change have $B=0$. 
\begin{table}[h]
    \centering
    \caption{Terminology. The field quantities use aligned time and the $L^2(q)$ norm. Expectations involving fitted fields are over the training sample.}
    \label{tab:risk-terminology}
    \small
    \setlength{\tabcolsep}{3pt}
    \renewcommand{\arraystretch}{1.12}
    \begin{tabular}{@{}>{\raggedright\arraybackslash\hyphenpenalty=10000}
    p{0.31\linewidth} p{\dimexpr0.69\linewidth-2\tabcolsep\relax}@{}}
    \toprule
    Term & Meaning and notation \\
    \midrule
    Label variance   &  $C_{\mathrm{FM}}, C_{\mathrm{DSM}}$: integrated conditional label variances in velocity units, using native time\\[2pt]
    Population discrepancy  & $\Delta=V_{\mathrm{FM}}-V_{\mathrm{pf}}$: difference between the aligned population fields \\[2pt]
    Structural bias & $B=\|\Delta\|^2$: squared norm of the population discrepancy \\[2pt]
    Mean estimation error & For FM, $\mathbb E \widehat V_{\mathrm{FM}, N} - V_{\mathrm{FM}}$, also referred to as estimator bias \\[2pt]
    Estimator variance &  Expected squared deviation of a fitted field from its mean across training samples\\[2pt]
    Common reference risk & $R_{\mathrm{VP}}(N), R_{\mathrm{FM}}(N)$: expected squared error to $V_{\mathrm{pf}}$ \\
    \bottomrule
    \end{tabular}
\end{table}

\section{Comparing finite-sample risk  under time alignment}\label{main:sec:labelvariance}
We now quantify how sample size affects the DSM--FM comparison.
For each method, different training samples produce different
aligned velocity estimates, and the  estimator’s expectation over training samples may differ
from the corresponding population velocity. The next proposition
quantifies these two effects, estimator variance and bias, and
their rates of decay as $N\to\infty$, while FM's structural bias
$B$ remains fixed.

\begin{proposition}[Finite-sample comparison of aligned velocity fields]
\label{thm:vp-fm-crossover}
For the  empirical DSM and FM minimizers defined in  (\ref{eq:empirical-dsm}) and (\ref{eq:empirical-fm}),  there exist
nonnegative  coefficients $\kappa_{\mathrm{VP}}$ and
$\kappa_{\mathrm{FM}}$, and a deterministic bias coefficient
$b_{\mathrm{FM}}\in L^2(q;\mathbb R^d)$,
all independent of $N$, such that
\begin{equation}
\begin{aligned}
 \E\|\widehat V_{\mathrm{VP},N}
       -\E\widehat V_{\mathrm{VP},N}\|^2
 &=\frac{\kappa_{\mathrm{VP}}}{N}+O(N^{-2}),\\
 \E\|\widehat V_{\mathrm{FM},N}
       -\E\widehat V_{\mathrm{FM},N}\|^2
 &=\frac{\kappa_{\mathrm{FM}}}{N}+O(N^{-2}),\\
 \E\widehat V_{\mathrm{FM},N}-V_{\mathrm{FM}}
 &=\frac{b_{\mathrm{FM}}}{N}+O(N^{-2}).
\end{aligned}
\label{main:eq:path-coefficients}
\end{equation}
The remainders are bounded uniformly for $N\geq1$, with the last
measured in $L^2(q)$. Set
\[
 D:=\kappa_{\mathrm{VP}}-\kappa_{\mathrm{FM}}
       -2\langle\Delta,b_{\mathrm{FM}}\rangle.
\]
There is a constant $C>0$, independent of $N$, such that
\begin{equation}
\left|
R_{\mathrm{FM}}(N)-R_{\mathrm{VP}}(N)
-B+\frac{D}{N}
\right|
\leq \frac{C}{N^2}.
\label{main:eq:crossover-summary}
\end{equation}
The aligned fields and comparison risks are invariant under smooth time reparametrizations with strictly positive derivative that fix the segment endpoints.
\end{proposition}

Thus $\kappa_{\mathrm{VP}}/N$ and $\kappa_{\mathrm{FM}}/N$
give the leading estimation variances, while $b_{\mathrm{FM}}/N$
is the mean estimation error of the aligned FM field.
This error interacts with $\Delta$, so $D$
is not merely a difference of variances. Explicit  formulas
for these coefficients are given in the proof.

\paragraph{Meaning of structural bias.}
As $N\to\infty$, $R_{\mathrm{VP}}(N)\to0$ and
$R_{\mathrm{FM}}(N)\to B$. Thus \(B\) reflects interpolation mismatch with the aligned VP reference. It does not arise from ODE sampling. It implies neither failure to learn FM’s target nor incorrect endpoint distributions. The proposition does not assert
$R_{\mathrm{FM}}(N)\geq B$ at finite $N$: the coefficient
$\kappa_{\mathrm{FM}}+2\langle\Delta,b_{\mathrm{FM}}\rangle$
has no prescribed sign.

\paragraph{Explicit crossover.}
Assume $B>0$, $D>0$, and $D^2>4BC$. For every integer $N\geq1$,
\begin{eqnarray}
\begin{aligned}
 \frac{D-\sqrt{D^2-4BC}}{2B}<N<\frac{D+\sqrt{D^2-4BC}}{2B}\\
 \Longrightarrow\quad R_{\mathrm{FM}}(N)<R_{\mathrm{VP}}(N),\nonumber\\
 N>\frac{D+\sqrt{D^2+4BC}}{2B}
\Longrightarrow\quad R_{\mathrm{VP}}(N)<R_{\mathrm{FM}}(N).
\end{aligned}
\end{eqnarray}
Thus, whenever the first interval contains an integer, FM has smaller
mean squared error at those finite sample sizes, while VP has smaller
error at every sample size beyond the second threshold. The
leading order approximation places the crossover at $N=D/B$;
the bound does not determine the ordering at the remaining sample sizes.
The proof is given in Appendix~\ref{sec:vp-fm-crossover}.

\section{Crossover experiment with atomic data}
\label{main:sec:compact-support}
We examine the sample size dependence predicted by Proposition \ref{thm:vp-fm-crossover} using an atomic distribution:
\begin{equation}
    p_0 = \sum_{j=0}^8 w_j \delta_{x_j}, \,\, x_j = -1 + \frac{j}{4}, \,\, w_j = \frac{\exp{(-8x_j^2)}}{\sum_{k=0}^8 \exp{(-8x_k^2)}}.
\end{equation}
Both VP corruption and straight-line FM give finite Gaussian mixtures, so the empirical conditional mean estimators of Section \ref{main:sec:setup} can be evaluated directly. We use the time interval $[\epsilon, T]=[0.2,0.8]$. On this interval, we set $\nu=1/16$ and define the VP
coefficients by
\begin{equation*}
    \alpha(r)^2 = \frac{1-\nu(1-r)^2-r^2}{1-\nu}, \quad \beta(r)=-\frac{\mathrm{d}}{\mathrm{d}r}\log\alpha(r)^2.
\end{equation*}
The resulting $\beta(r)$ is strictly positive on $[\epsilon, T]$. Before $\epsilon$, we use a smooth positive extension whose accumulated noise matches $\alpha(\epsilon)$, as detailed in Appendix \ref{app:compact-experiment-details}. We evaluate both methods under \(q_t=p_{\mathrm{FM}}(\tau_{\mathrm{FM}}(t),\cdot)\), where \(\tau_{\mathrm{FM}}\) maps aligned time \(t\) back to native time along the population FM path, as described in Section \ref{main:sec:path-comparison}. This evaluation distribution is fixed independently of the training sample.

We examine whether FM has lower risk at smaller sample sizes
and VP-DSM at larger sample sizes. We use the bias--variance
decomposition to explain how their risk difference changes with $N$.
For each of the eight sample sizes $N$ between
$16$ and $65536$, we estimate the risks
in~(\ref{main:eq:path-risk}) by averaging over $2048$
independently drawn training datasets, each containing $N$
observations. VP-DSM and FM share the same
training dataset in each repetition.
The Gaussian kernel conditional means are evaluated directly,
while the speed, clock, and risk integrals are computed by
numerical quadrature. Thus, the experiment isolates
variation across training datasets without neural network approximation or optimization error.

\begin{figure}[!t]
    \centering
    \begin{subfigure}{\linewidth}
        \centering
    \includegraphics[width=\linewidth]
    {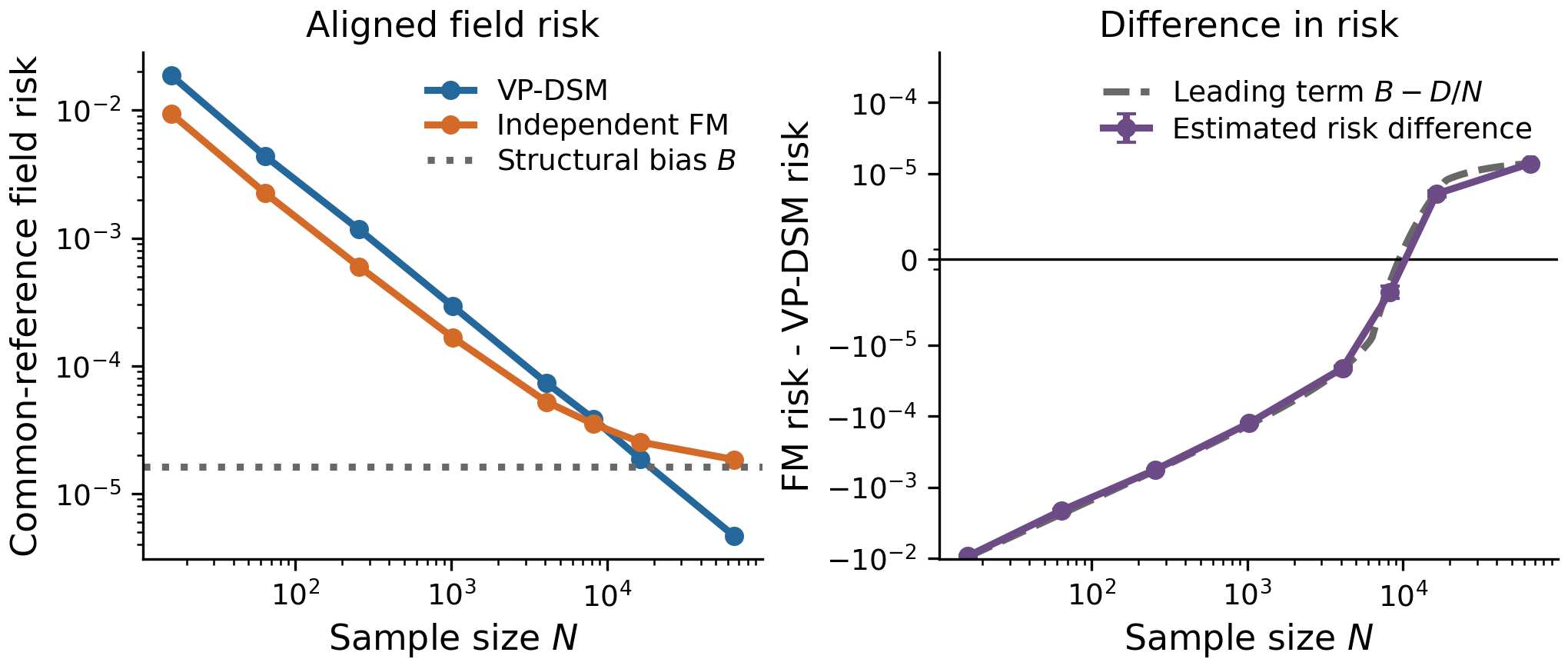}
        \caption{Aligned risks and their difference.}
        \label{fig:aligned-risks}
    \end{subfigure}

    \par\smallskip

    \begin{subfigure}{\linewidth}
        \centering
        \includegraphics[width=\linewidth]
            {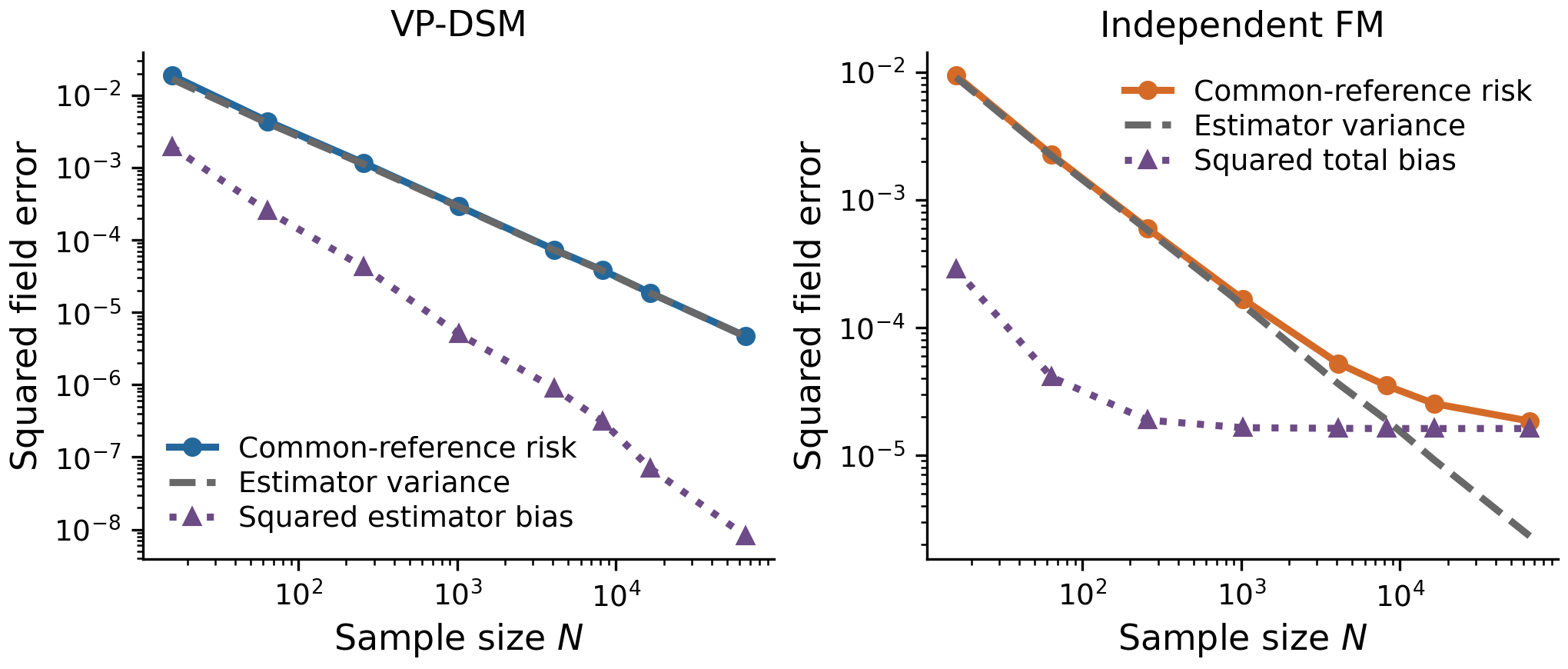}
        \caption{Bias--variance decomposition.}
        \label{fig:bias-variance-decomp}
    \end{subfigure}
    \par\smallskip
    \begin{subfigure}{\linewidth}
        \centering
        \includegraphics[width=\linewidth]
            {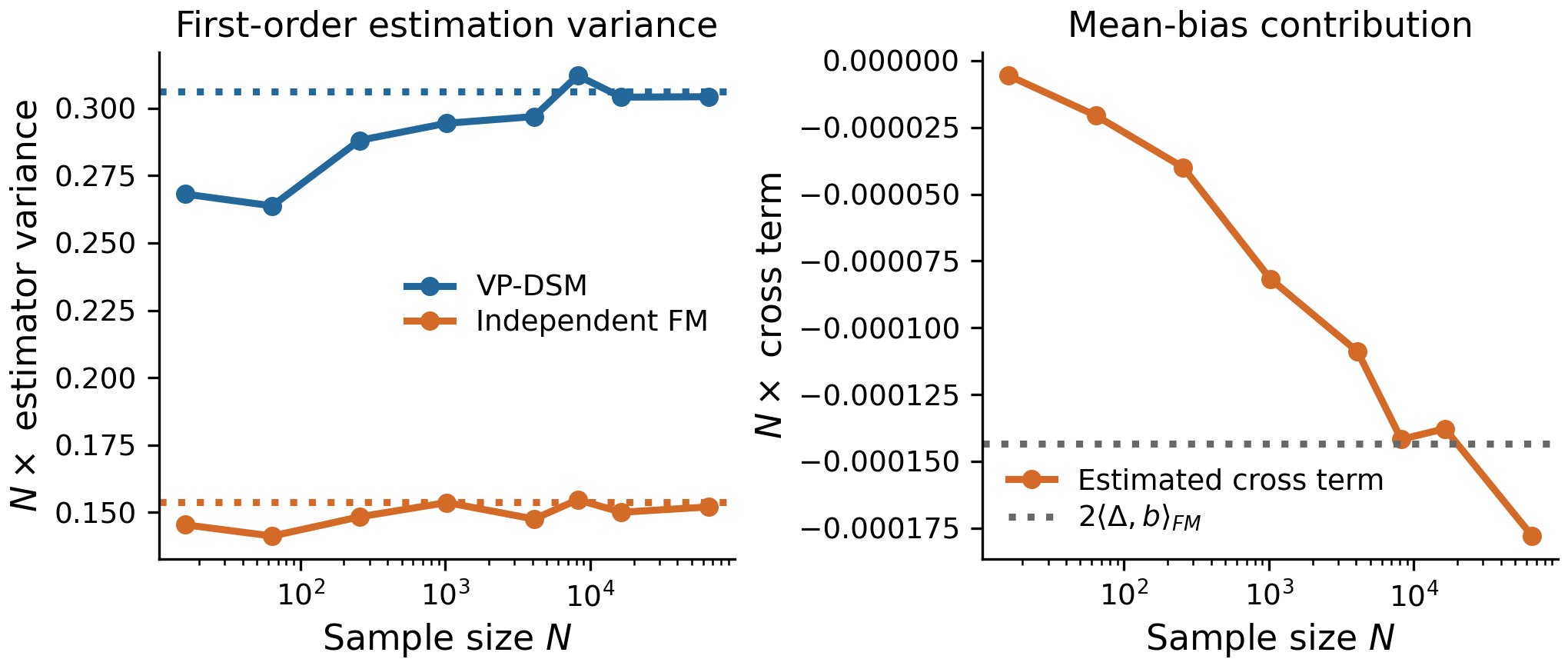}
        \caption{First-order variance and mean-bias terms.}
        \label{fig:first-order-variance}
    \end{subfigure}
    \caption{Aligned risk comparison for the nine atom  distribution. (a) FM has lower risk at smaller sample sizes, while VP-DSM has lower risk at larger sample sizes; difference is compared with $B-D/N$. (b) Empirical variance and squared bias contributions. (c) Variance and the FM cross term multiplied by $N$; dotted lines indicate population coefficients.}
    \label{fig:aligned-field-comparison}
    \vspace{-20pt}
\end{figure}

FM has lower risk at $N=8192$, whereas VP-DSM has lower risk at
$N=16384$ (Figure~\ref{fig:aligned-risks}). The estimated differences
$R_{\mathrm{FM}}-R_{\mathrm{VP}}$ are $-3.40\times10^{-6}$ and
$6.66\times10^{-6}$, with approximate simultaneous $95\%$ intervals
$[-4.03,-2.77]\times10^{-6}$ and $[6.34,6.97]\times10^{-6}$,
respectively. The computed coefficients,
$B\approx1.6130\times10^{-5}$ and $D\approx0.1525$, give a
leading-order prediction of equal risks at $N=D/B\approx9454$,
consistent with the observed change between these two sample sizes. Figure~\ref{fig:bias-variance-decomp} explains this change:
FM benefits from lower estimation variance at smaller sample sizes,
but its structural bias remains as estimation errors decrease.
Figure~\ref{fig:first-order-variance} further supports the predicted
$N^{-1}$ variance scaling: the variances multiplied by $N$ approach
their population coefficients. The smaller FM bias contribution
shows greater relative sampling variability. Details on the schedule, evaluation law, and atom-count comparisons are in Appendix~\ref{app:compact-experiment-details}.

\section{Gaussian mixture diagnostics}
\label{main:sec:gaussian-case-study}
Section~\ref{main:sec:compact-support} examines how sample size affects the relative risks of DSM and FM. We now use a Gaussian mixture model to examine how conditional label noise relates to finite-sample estimator variance and how structural bias differs from endpoint error. Explicit population fields provide a reference for evaluating the fitted velocities in a controlled regression experiment. This supplementary setting uses Brownian diffusion and a noncompact data distribution. All experiments in this section use native time, denoted by $t$. 

Take $p_0=\tfrac12\mathcal N(-m,\sigma_0^2)
+\tfrac12\mathcal N(m,\sigma_0^2)$, with $m=2$,
$\sigma_0=0.5$, and $T=1$.
Brownian noising gives $X_t=X_0+\sqrt{2t}\,Z$ with density $p_t$,
where $X_0\sim p_0$ and $Z\sim\mathcal N(0,1)$ are independent.
FM draws $\bar X_0\sim p_0$ and $\bar X_1\sim p_1$ independently,
where $p_1$ is the Brownian terminal law, and sets
$\bar X_t=(1-t)\bar X_0+t\bar X_1$ with target
$u_t=\bar X_1-\bar X_0$. Write $\pFM(t)$ for the law of $\bar X_t$.
The population velocities are $\vpf=-\partial_x\log p_t$ and
$\vFM(t,x)=\E[u_t\mid\bar X_t=x]$.

With the DSM target $Y_t=(X_0-X_t)/(2t)$, we compute label
variances and structural bias in the original time variable:
\[
\begin{aligned}
 \CDSM&=\int_\varepsilon^1\E\Var(Y_t\mid X_t)\dd t,\\
 \CFM&=\int_\varepsilon^1\E\Var(u_t\mid\bar X_t)\dd t,\\
 \BFM(q)&=\int_\varepsilon^1
   \E_{X\sim q_t}|\vFM(t,X)-\vpf(t,X)|^2\dd t.
\end{aligned}
\]
Write $\BFM:=\BFM(\pFM)$.
Explicit formulas and derivations are in
Appendix~\ref{app:gaussian-derivations}.

\begin{figure}[t]
  \centering
  \safegraphic[width=\linewidth]
    {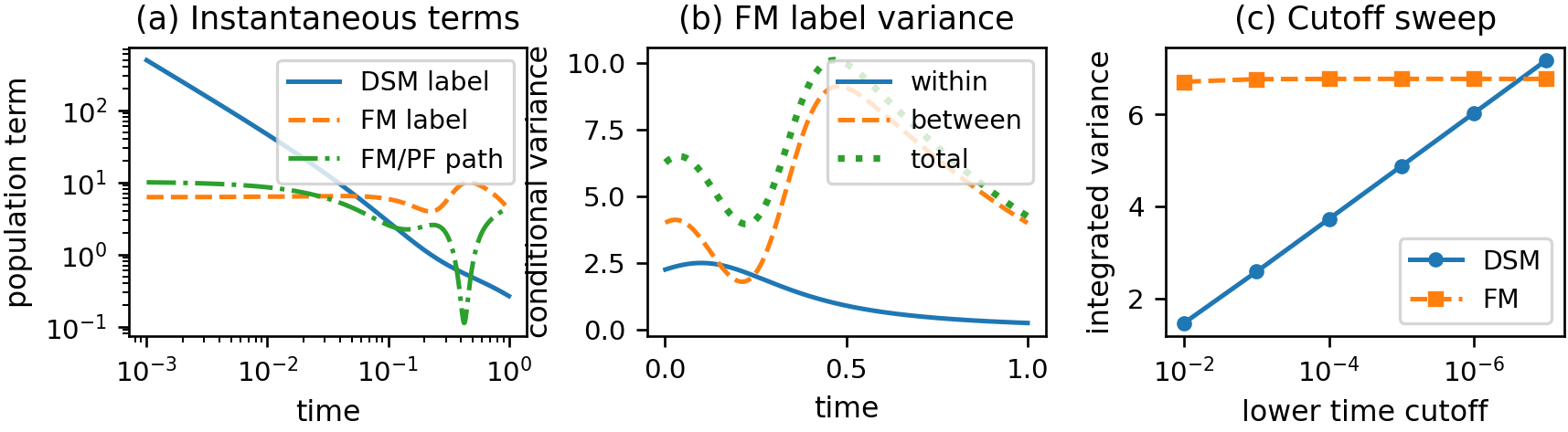}
  \caption{Population label noise diagnostics. \textbf{Left}: The Brownian DSM label variance grows near $t=0$. \textbf{Middle}: Independent FM is dominated by uncertainty about the endpoint-component pair. \textbf{Right}: The integrated ordering depends on the cutoff, time sampling scheme, coupling, and target parameterization.}
  \label{main:fig:population}
\end{figure}

\paragraph{Label variance ordering depends on the cutoff.}
(\ref{eq:dsm-mixture-variance}) gives
\begin{equation}
 \CDSM\geq\frac12\log\!\left[
 \frac{T(\sigma_0^2+2\varepsilon)}
      {\varepsilon(\sigma_0^2+2T)}\right].
 \label{main:eq:cutoff}
\end{equation}
Thus, $\CDSM\to\infty$ as $\varepsilon\downarrow0$, while
$\CFM\leq(1-\varepsilon)\E|\bar X_1-\bar X_0|^2$ remains bounded.
FM therefore has lower label variance for sufficiently small
$\varepsilon$, but not necessarily for larger cutoffs
(Figure~\ref{main:fig:population}, right;
Table~\ref{app:tab:cutoff}).

\paragraph{Structural bias is not endpoint error.}
FM and Brownian diffusion share the endpoint distributions
$p_0$ and $p_1$, but their intermediate distributions and velocity
fields differ (Figure~\ref{app:fig:path-geometry}).
At the midpoint,
\[
\begin{aligned}
\Var_{p_{1/2}}(X)
 &=m^2+\sigma_0^2+1=5.25,\\
\Var_{\pFM(1/2)}(X)
 &=\tfrac14\Var(\bar X_0)+\tfrac14\Var(\bar X_1)=2.625.
\end{aligned}
\]
Moreover, the Brownian variance is at least
$m^2+\sigma_0^2=4.25$ at every time, exceeding the FM midpoint
variance. No time reparameterization can make the two
distribution paths identical. Correct endpoint distributions
can thus coexist with nonzero structural bias.
\begin{figure}[t]
    \centering
    \includegraphics[width=\linewidth]{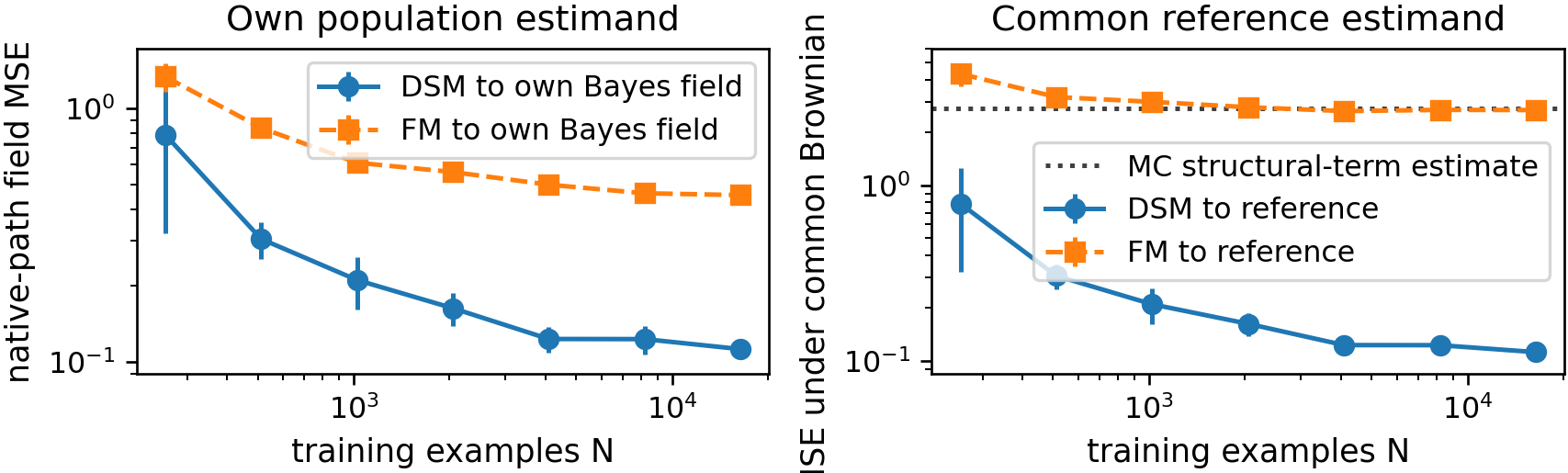}
    \caption{\textbf{Left}: error relative to each objective's population field under its native marginal. \textbf{Right}: error relative to the common Brownian reference field under $p_t$. The dotted line estimates the FM structural bias under the common Brownian evaluation measure. Error bars are normal approximation 95\% confidence intervals; they include training, evaluation, and feature-map randomness.}
    \label{main:fig:finite-gaussian}
    \vspace{-10pt}
\end{figure}
\paragraph{Finite-sample Gaussian regression.} 
We fit DSM and FM using the same random feature ridge architecture and regularization, with a shared feature map within each of ten runs. Here $N$ counts sampled training pairs, rather than the clean observations used to construct the empirical conditional means as in Sec. \ref{main:sec:setup}. 

Figure~\ref{main:fig:finite-gaussian} shows that DSM has lower error relative to the Brownian reference at every tested sample size. All evaluations use the original time variable.
At $N=16384$, the errors relative to each method's population
velocity are $0.112\pm0.010$ for DSM under $p_t$ and
$0.455\pm0.031$ for FM under $\pFM(t)$. Evaluating FM against the Brownian reference under $p_t$ gives the larger error $2.691\pm0.097$. 

Under the Brownian evaluation law $p_t$, FM's native time structural bias is $2.737\pm0.024$ and its estimation error is $0.514\pm0.069$. The interaction term is $-0.561\pm0.071$, bringing the total point estimate slightly below the structural bias. The main contribution to FM's reference error at this sample size is therefore its structural bias. More accurate estimation of FM's own population velocity alone cannot remove this discrepancy. See Appendix~\ref{app:protocol-gaussian} for the experimental details.

\paragraph{Imbalanced Gaussian mixture.} 
To examine whether average error conceals errors on rare components, we compare balanced and unequal weights in an eight-component Gaussian mixture, keeping the component distributions fixed. We evaluate both methods against the same Brownian reference using $p_t$-weighted MSE, equal component weighting, and
evaluation restricted to rare components. All components are isotropic Gaussians whose centers
lie on a circle with radius $4$, with common standard deviation $0.55$:
\begin{equation}
  w_k^{\rm bal}=1/8,
  \quad
  w_{1:6}^{\rm imb}=0.16,
  \quad
  w_{7:8}^{\rm imb}=0.02.
  \label{main:eq:long-tail-weights}
\end{equation}
The two rare modes contain $4\%$ total mass. Training uses uniform time sampling on $[10^{-2},1]$, affine, 160 Fourier, and $7\times7$ spatial radial features with one time interaction, ridge $2\times10^{-5}$, and $N\in\{1000,2000,4000,8000,16000\}$. At the largest $N$, a 64-step midpoint ODE starts from the common Brownian terminal law; time is clipped only on the final interval below $10^{-2}$. At $N=16{,}000$, we additionally run a matched single-seed neural comparison using the same architecture, training and sampling budgets for both methods. For both methods, reference field errors on rare components are substantially larger than the overall $p_t$-weighted MSE suggests. Low average error therefore does not ensure accurate velocity estimates on rare components, consistent with \cite[Sec.~7.3]{cont2026}. Details are in Appendix~\ref{app:protocol-long-tail}.

\section{Neural field estimation on MNIST and CIFAR-10}
\label{main:sec:mnist}
\begin{figure}[!h]
    \centering
    \includegraphics[width=0.7\linewidth]{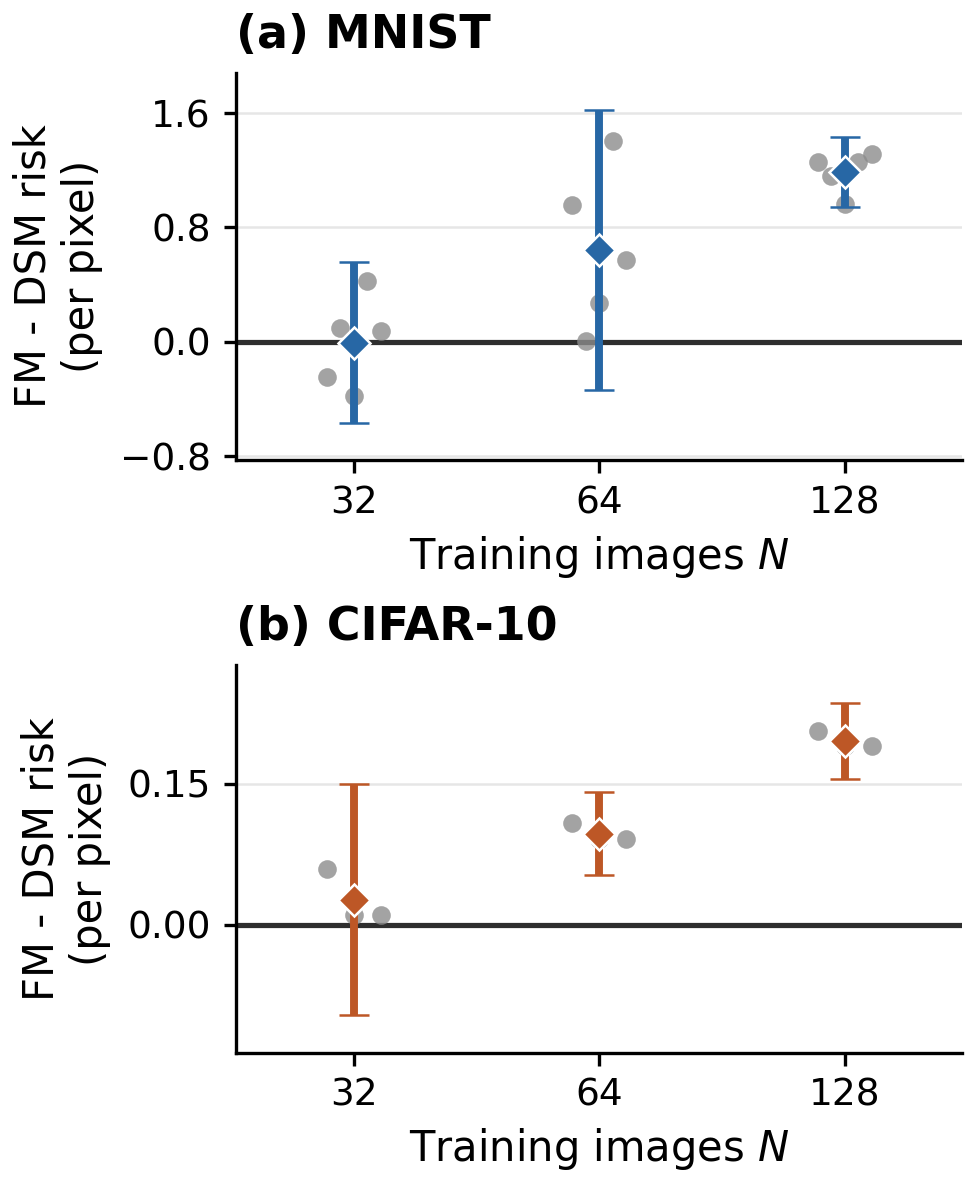}
    \caption{Common reference risk differences, per pixel. Positive values favor VP-DSM. Approximate simultaneous $95\%$ confidence intervals use paired differences across training repetitions, with adjustment over the three sample sizes separately within each dataset.}
    \label{fig:image-data-reference-risk}
\end{figure}
We extend the synthetic experiments in Sections~\ref{main:sec:compact-support}--\ref{main:sec:gaussian-case-study} to neural VP-DSM and independent linear FM on MNIST \citep{lecun1998gradient} and CIFAR-10 \citep{krizhevsky2009learning}, where the population VP field is unknown. For $N\in\{32,64,128\}$, we use paired training subsets and initializations, matched architectures within each dataset, and $5000$ optimization steps per fit. Both fitted fields are expressed in the data-to-noise time direction and evaluated in aligned time on identical held-out VP states and conditional velocity labels, independently of training. The aligned labels have conditional mean $V_{\mathrm{pf}}(t,\widetilde X_t)$, so their conditional variance cancels in the expected difference of squared errors. We can therefore estimate the reference risk difference without evaluating $\vpf$ directly. Errors are reported per pixel; Appendix~\ref{app:mnist-details} gives experimental details.

Under these architectures and training budgets, Figure~\ref{fig:image-data-reference-risk} indicates lower risk for VP-DSM at $N=128$ on MNIST and at $N=64,128$ on CIFAR-10. At these sample sizes, the confidence intervals include zero, so the experiments do not determine which method has lower risk.

\section{Interpretation and Conclusion}
Comparing DSM and FM requires a fixed reference and consistent treatment of time parameterizations. Our analysis gives sufficient conditions for a reversal in common reference risk as sample size increases, accounting for structural bias, estimation variance, and mean-bias interaction. The experiment in Sec. \ref{main:sec:compact-support} exhibits this reversal, with opposite risk orderings on either side of the leading order crossing prediction. The central implication is that learning a method's own population field and approximating a common reference are distinct statistical objectives. As estimation error decreases, structural bias can become decisive, reversing an  advantage in reference field accuracy. Risk ordering thus depends jointly on  probability paths,  estimators, and the evaluation law. This explains why conditional label variance alone cannot justify preference for one method: the comparison must also account for the field being learned and its relation to the reference.

The theoretical comparison fixes the evaluation family $q_t$ independently of the training sample and assumes compactly supported clean data, a smooth positive VP schedule, positive time truncation, and empirical conditional means with exact Gaussian augmentation. 
In the neural experiments, the measured gaps include
approximation and optimization effects as well as finite-sample estimation error; deriving corresponding finite-sample risk guarantees, accounting for these errors, remains a future direction. 

\bibliography{aistats2027_conference}
\bibliographystyle{abbrvnat}
 
\clearpage
\appendix
\addtocontents{toc}{\protect\setcounter{tocdepth}{0}}
\onecolumn
\numberwithin{equation}{section}
\section{Estimator regularity and technical proofs}
\label{sec:vp-fm-crossover}

We use the setup of Section~\ref{main:sec:setup}: fixed cutoffs,
compactly supported clean data, exact Gaussian augmentation, and
unrestricted regression predictors. The evaluation laws $q_t$ are
fixed, and each fitted velocity is aligned using its own clock.

\paragraph{Empirical estimators.}
Let $\varphi_h$ denote the density of $\mathcal N(0,h^2I_d)$.
At native time $r$, the corruption kernels are
\begin{align}
 k_{\mathrm{VP}}(r,x;y)
 &=\varphi_{\sigma(r)}(x-\alpha(r)y),\nonumber\\
 k_{\mathrm{FM}}(r,x;y)
 &=\varphi_r(x-(1-r)y).
 \label{eq:vp-fm-kernels}
\end{align}
Given a clean observation $y$ and current state $x$, the
corresponding velocity labels are
\begin{align}
 u_{\mathrm{VP}}(r,x;y)
 &=-\frac{\beta(r)}2x+
     \frac{\beta(r)}{2\sigma(r)^2}(x-\alpha(r)y),\nonumber\\
 u_{\mathrm{FM}}(r,x;y)&=\frac{x-y}{r}.
 \label{eq:vp-fm-conditional-labels}
\end{align}
The VP label is obtained by converting the denoising score label
to velocity units; DSM still fits the score.
Squared-loss projection makes each empirical minimizer the
conditional mean under the empirical clean-data law. Consequently,
\begin{equation}
\begin{aligned}
 \widehat s_N(r,x)
 =\nabla_x\log\left[\frac1N\sum_{i=1}^N
                         k_{\mathrm{VP}}(r,x;X_i)\right],&&
 \widehat v_N(r,x)
 =\frac{\sum_{i=1}^N k(r,x;X_i)u(r,x;X_i)}
         {\sum_{i=1}^N k(r,x;X_i)}.
\end{aligned}
 \label{eq:vp-fm-empirical-ratio}
\end{equation}
In the second formula, choose either method's $k,u$; for VP this
equals $-\beta(r)(x+\widehat s_N(r,x))/2$. All denominators are
positive, and these formulas select continuous versions of the
minimizers. Replacing the sums by clean-law integrals gives the
population fields. \paragraph{A diffusion representation of linear FM.}

Let $p_{\mathrm{FM}}(t,\cdot)$ denote the density of
$\bar X_t=(1-t)X_0+tZ$. Gaussian conditioning gives
\begin{equation}
\label{eq:fm-pf-representation}
v_{\mathrm{FM}}(t,x)
=-\frac{x}{1-t}
-\frac{t}{1-t}\nabla_x\log p_{\mathrm{FM}}(t,x).
\end{equation}
On $[\varepsilon,T]$, consider
\begin{equation}
\label{eq:fm-associated-diffusion}
dY_t=-\frac{Y_t}{1-t}\,dt
+\sqrt{\frac{2t}{1-t}}\,dW_t,
\qquad
Y_\varepsilon=(1-\varepsilon)X_0+\varepsilon Z,
\end{equation}
where $X_0\sim p_0$ and $Z\sim\mathcal N(0,I_d)$ are independent
of each other and of subsequent Brownian increments.
Solving this linear SDE gives
\[
Y_t\mid X_0
\sim \mathcal N\bigl((1-t)X_0,t^2I_d\bigr).
\]
Thus $Y_t$ and $\bar X_t$ have the same distribution at each time,
and \eqref{eq:fm-pf-representation} is the SDE's probability-flow
velocity. The same construction applies to the empirical data law.
Lemma~\ref{lem:uniform-truncated-flows} establishes well-posedness
and transport for the corresponding population and empirical ODEs.

\paragraph{Regularity of the aligned velocities.}
Fix either method and suppress its method subscript. Let
$\mathcal P(S)$ be the probability laws supported on the compact
clean-data set $S$. For $P\in\mathcal P(S)$, write
\[
 p[P](r,x)=\int k(r,x;y)P(\dd y),\qquad
 v[P](r,x)=\frac{\int k(r,x;y)u(r,x;y)P(\dd y)}{p[P](r,x)}.
\]
The kernels $k$ and labels $u$ are given in
\eqref{eq:vp-fm-kernels} and \eqref{eq:vp-fm-conditional-labels}.
Here $r\in[\varepsilon,T]$ is native time. Apply
\eqref{main:eq:arc-flow}--\eqref{main:eq:raw-flow} to this
density--velocity pair, and denote its aligned velocity by $G(P)$.
Thus $G(p_0)$ is the aligned population velocity and
$G(\widehat p_0)=\widehat V_N$, where
$\widehat p_0=N^{-1}\sum_{i=1}^N\delta_{X_i}$.
Throughout the argument, the evaluation laws $q_t$ and the
$L^2(q)$ inner product are fixed: replacing $p_0$ by $P$ changes
the estimated field and its clock, not the comparison measure.

\begin{lemma}[Uniform regularity of the aligned velocities]
\label{lem:aligned-path-regularity}
For both methods, the native speeds are bounded above and away
from zero uniformly over $P\in\mathcal P(S)$ and
$r\in[\varepsilon,T]$. Consequently their normalized clocks have
well-defined smooth inverses. There is a Hilbert space containing
$\mathcal P(S)$ such that $G$ has uniformly bounded derivatives
through order four along every probability-law segment, as a map
into $L^2(q)$. In particular, its third-order Taylor expansion
along such a segment has a remainder bounded by a constant times
the fourth power of the Hilbert norm of the law increment.
\end{lemma}

\begin{proof}
The clean posterior mean lies in
$\operatorname{conv}(S)$, so the velocity formulas give
$\|v[P](r,x)\|\leq C(1+\|x\|)$ uniformly in $P,r$.
The Gaussian kernels also give the uniform tail bound
$p[P](r,x)\leq C\exp(-c\|x\|^2)$ for some $c>0$.
Thus the native kinetic speed
\[
 a(P,r)^2=\int\|v[P](r,x)\|^2p[P](r,x)\dd x
\]
is finite and uniformly bounded.

If $a(P,r)=0$, strict positivity of $p[P]$ and continuity of
$v[P]$ imply $v[P](r,x)=0$ for every $x$. For VP this gives
$\nabla\log p[P](r,x)=-x$, hence $p[P](r)=\mathcal N(0,I_d)$.
The Gaussian convolution formula and
$\alpha(r)^2+\sigma(r)^2=1$ then imply
$P=\mathcal N(0,I_d)$ by characteristic functions. For FM,
$v[P]=0$ gives $\nabla\log p[P](r,x)=-x/r$, hence
$p[P](r)=\mathcal N(0,rI_d)$; deconvolving the noise of variance
$r^2I_d$ and undoing the factor $1-r$ gives
$P=\mathcal N(0,r(1-r)^{-1}I_d)$.
Both conclusions contradict compact support. Hence $a(P,r)>0$.
Gaussian kernel continuity and the preceding uniform tail bound
show that $(P,r)\mapsto a(P,r)$ is continuous for the weak topology
on $\mathcal P(S)$. Compactness therefore gives
\begin{equation}
 0<c\leq a(P,r)\leq C<\infty
 \qquad(P\in\mathcal P(S),\ \varepsilon\leq r\leq T).
 \label{eq:uniform-ensemble-speed}
\end{equation}

We give details of the differentiability needed for the
finite-sample remainder, including the integration over all of
$\mathbb R^d$. Choose a bounded smooth domain $U$ containing $S$
in its interior and an integer $m>d/2+1$. Regard probability laws
as elements of the Hilbert space
$\mathcal E=H^m(U)^*$ by integration against Sobolev functions.
Sobolev embedding makes $y\mapsto\delta_y$ bounded and continuous
from $S$ into $\mathcal E$. Consequently $\mathcal P(S)$ is
compact and convex in $\mathcal E$.

For every required finite order of differentiation in $r$,
differentiating a Gaussian in $r$ or $y$ gives a polynomial in
$(x,y)$ times that Gaussian, with bounded coefficients on the
truncated time interval. Comparing the largest kernel value on
$\overline U$ with the smallest on $S$ therefore yields
\begin{equation}
 \frac{
  \|\partial_r^j k(r,x;\cdot)\|_{H^m(U)}
  +\|\partial_r^j(ku)(r,x;\cdot)\|_{H^m(U)}
 }{p[P](r,x)}
 \leq C(1+\|x\|)^M e^{C\|x\|},
 \label{eq:aligned-kernel-derivative-bound}
\end{equation}
uniformly in $P,r,x$. Constants may depend on the finite
derivative order. Indeed, the common quadratic term
$-\|x\|^2/(2\sigma(r)^2)$, or $-\|x\|^2/(2r^2)$,
cancels in this kernel ratio; only a linear exponential in
$\|x\|$ remains.

Write $n[P]=\int ku\,\dd P$ temporarily. Both $p[P]$ and $n[P]$
depend linearly on $P$, and their directional derivatives satisfy
\eqref{eq:aligned-kernel-derivative-bound} times the
$\mathcal E$ norm of the direction. Differentiating
\[
 a(P,r)^2=\int\frac{\|n[P](r,x)\|^2}{p[P](r,x)}\dd x
\]
through four law derivatives produces a finite sum of terms
bounded in absolute value by
\[
 p[P](r,x)\,C(1+\|x\|)^M e^{C\|x\|}
 \prod_{i=1}^j\|h_i\|_{\mathcal E},\qquad 1\leq j\leq4.
\]
The same bound holds after any of the finitely many native time
derivatives needed below. The uniform Gaussian tail makes these
bounds integrable, so differentiation under the integral is
valid and all these derivatives are uniformly bounded.

Taking a square root is smooth by
\eqref{eq:uniform-ensemble-speed}. Define, as in the main text,
\[
 L(P)=\int_\varepsilon^T a(P,r)\dd r,\qquad
 \ell(P,r)=\frac{1}{L(P)}\int_\varepsilon^r a(P,u)\dd u,
 \qquad \tau(P,\cdot)=\ell(P,\cdot)^{-1}.
\]
Integration and normalization preserve the derivative bounds.
Moreover $\partial_r\ell=a/L$ is uniformly bounded away from
zero. Repeated differentiation of
$\ell(P,\tau(P,t))=t$ therefore gives uniformly bounded law
derivatives of $\tau$ through order four, including the required
mixed time derivatives. The aligned velocity is
\[
 G(P)(t,x)=\frac{L(P)}{a(P,\tau(P,t))}
                 v[P](\tau(P,t),x).
\]
The quotient rule, \eqref{eq:aligned-kernel-derivative-bound},
and the preceding bounds now give, for $0\leq j\leq4$,
\[
 \|D^jG(P)[h_1,\ldots,h_j](t,x)\|
 \leq C(1+\|x\|)^M e^{C\|x\|}
       \prod_{i=1}^j\|h_i\|_{\mathcal E}.
\]
For $j=0$ the empty product is one. The Gaussian-moment assumption
on $q_t$ makes this envelope square-integrable in $L^2(q)$,
uniformly in $P$. It includes the original FM evaluation laws:
their aligned population densities satisfy a uniform Gaussian
tail bound because $\tau(t)\in[\varepsilon,T]$ and $S$ is compact.

These formulas define continuous bounded multilinear derivatives
at probability laws. Along each segment $P+s(Q-P)$, with
$0\leq s\leq1$, they are its ordinary derivatives, with one-sided
derivatives at the endpoints. The same dominated bounds give
continuity along the segment and the fourth-order integral
remainder. No extension to an open neighborhood of arbitrary
signed laws, whose convolutions need not stay positive, is
required.
\end{proof}
\begin{lemma}[Uniform flows on the truncated interval]
\label{lem:uniform-truncated-flows}
Let $P$ range over the probability laws supported on $S$, and
write $p_A[P]$ and $v_A[P]$ for the corresponding marginal
densities and native velocities, where
$A\in\{\mathrm{VP},\mathrm{FM}\}$.
Set
\[
M_S=\frac{\operatorname{diam}(S)^2}{4}.
\]
For every $r\in[\varepsilon,T]$,
\begin{align}
\label{eq:vp-uniform-lipschitz}
\operatorname{Lip}_x(v_{\mathrm{VP}}[P](r,\cdot))
&\le
\frac{\beta(r)\alpha(r)^2}{2}
\left(\frac{1}{\sigma(r)^2}
+\frac{M_S}{\sigma(r)^4}\right),\\
\label{eq:fm-uniform-lipschitz}
\operatorname{Lip}_x(v_{\mathrm{FM}}[P](r,\cdot))
&\le
\frac{1}{r}+\frac{(1-r)M_S}{r^3}.
\end{align}
Both fields also satisfy a linear-growth bound uniform in
$P$ and $r$.

Consequently, each field generates a unique global classical
flow on $[\varepsilon,T]$. Its maps
$\Phi_A^P(r,s,\cdot)$ are $C^1$ diffeomorphisms and satisfy,
for all $r,s\in[\varepsilon,T]$,
\begin{equation}
\label{eq:own-marginal-transport}
\bigl(\Phi_A^P(r,s,\cdot)\bigr)_{\#}
\bigl(p_A[P](s,x)\,dx\bigr)
=p_A[P](r,x)\,dx.
\end{equation}
The aligned fields have the same properties with respect to
their aligned marginal paths. The spatial Lipschitz,
linear-growth, and two-sided divergence bounds can be chosen
uniformly over $P$, and hence over empirical samples and $N$,
for fixed $S,\varepsilon,T$, and $\beta$.
\end{lemma}

\begin{proof}[Proof of
Proposition~\ref{prop:label-covariance-jacobians}
and Lemma~\ref{lem:uniform-truncated-flows}]
For a Gaussian corruption
\[
X=\lambda X_0+\eta Z,
\qquad X_0\sim P,\qquad \lambda,\eta>0,
\]
let
\[
m_P(x)=\mathbb E_P[X_0\mid X=x],
\qquad
\Sigma_P(x)=\operatorname{Cov}_P(X_0\mid X=x).
\]
Differentiation of the Gaussian posterior gives
\begin{equation}
\label{eq:posterior-mean-derivative}
\nabla_xm_P(x)=\frac{\lambda}{\eta^2}\Sigma_P(x).
\end{equation}
Equivalently, the marginal density satisfies
\[
\nabla_x^2\log p(x)
=-\frac{1}{\eta^2}I_d
+\frac{\lambda^2}{\eta^4}\Sigma_P(x),
\]
the Gaussian-smoothing identity used in
\citet[Proposition~5.3]{cont2026}.
These formulas do not require $P$ to have a density.

For the VP and FM corruptions, denote the corresponding
posterior covariances by $\Sigma_{\mathrm{VP},P}(r,x)$
and $\Sigma_{\mathrm{FM},P}(r,x)$.
The conditional means of the labels in Appendix~A give
\[
v_{\mathrm{VP}}[P](r,x)
=\frac{\beta(r)\alpha(r)}{2\sigma(r)^2}
\bigl(\alpha(r)x-m_{\mathrm{VP},P}(r,x)\bigr),
\qquad
v_{\mathrm{FM}}[P](r,x)
=\frac{x-m_{\mathrm{FM},P}(r,x)}{r}.
\]
Applying~\eqref{eq:posterior-mean-derivative} yields
\begin{align*}
\nabla_xv_{\mathrm{VP}}[P](r,x)
&=\frac{\beta(r)\alpha(r)^2}{2\sigma(r)^2}I_d
-\frac{\beta(r)\alpha(r)^2}{2\sigma(r)^4}
 \Sigma_{\mathrm{VP},P}(r,x),\\
\nabla_xv_{\mathrm{FM}}[P](r,x)
&=\frac{1}{r}I_d
-\frac{1-r}{r^3}\Sigma_{\mathrm{FM},P}(r,x).
\end{align*}
Moreover, conditioning the labels on their respective inputs
gives
\[
\Gamma_{\mathrm{VP},P}
=\frac{\beta^2\alpha^2}{4\sigma^4}
 \Sigma_{\mathrm{VP},P},
\qquad
\Gamma_{\mathrm{FM},P}
=\frac{1}{r^2}\Sigma_{\mathrm{FM},P}.
\]
Substitution proves
\eqref{eq:vp-label-jacobian}--\eqref{eq:fm-label-jacobian},
including their empirical-law versions.

Every posterior distribution of $X_0$ is supported on $S$.
For a unit vector $e$, the range of $e^\top X_0$ has length
at most $\operatorname{diam}(S)$, so
\[
0\le e^\top\Sigma_{A,P}(r,x)e\le M_S.
\]
Thus $0\preceq\Sigma_{A,P}(r,x)\preceq M_S I_d$.
The displayed Jacobian formulas imply
\eqref{eq:vp-uniform-lipschitz}--\eqref{eq:fm-uniform-lipschitz}.
Also, each posterior mean lies in $\operatorname{conv}(S)$.
The velocity formulas therefore give
\[
|v_A[P](r,x)|\le C(1+|x|),
\]
uniformly over $P$ and $r\in[\varepsilon,T]$.

Gaussian smoothing makes these velocities continuously
differentiable in space. Their global Lipschitz and
linear-growth bounds imply existence and uniqueness of
classical forward and reverse flows, whose maps are
$C^1$ diffeomorphisms. They also imply
\[
|\nabla_x\cdot v_A[P](r,x)|
\le d\,\operatorname{Lip}_x(v_A[P](r,\cdot)),
\]
providing integrable bounds for both signs of the divergence.

The VP marginals satisfy the continuity equation by the
probability-flow rewriting of their Fokker--Planck equation.
For FM, differentiating
$\mathbb E_P[\varphi((1-r)X_0+rZ)]$ for a smooth compactly
supported test function $\varphi$ gives
\[
\frac{d}{dr}\int\varphi(x)p_{\mathrm{FM}}[P](r,x)\,dx
=
\int\nabla\varphi(x)\cdot v_{\mathrm{FM}}[P](r,x)
p_{\mathrm{FM}}[P](r,x)\,dx.
\]
Uniqueness of transport by these classical flows proves
\eqref{eq:own-marginal-transport} in both time directions.
This directly verifies, in the present smooth setting, the
transport and reversal properties treated under weaker
regularity assumptions in
\citet[Thm~4.5 and Corollary~4.12]{cont2026};
see also \citet[Section~2]{cont2026b}.

Finally, the preceding lemma bounds the native speeds above
and away from zero, uniformly over $P$.
Consequently, the derivatives of the fitted inverse clocks
are uniformly bounded. Multiplying a native velocity by
its clock derivative preserves the stated spatial
regularity and growth bounds. The aligned transport
identities follow by time reparameterization.
\end{proof}

\noindent
These conclusions concern transport between positive-time
smoothed marginals. They do not assert a regular invertible
flow from an atomic clean-data law at time zero, and the
bounds need not remain uniform as $\varepsilon\downarrow0$.
They also concern the exact empirical conditional-mean
estimators; dynamical regularity of independently trained
neural fields requires separate control
\citep[Sections~3--4]{cont2026b}.
\paragraph{Proof of Proposition~\ref{thm:vp-fm-crossover}.}
\begin{proof}
\emph{Population coefficients and finite-sample expansion.}
Continue to fix either method. For $X\sim p_0$, define the
centered random law increment $Z=\delta_X-p_0\in\mathcal E$.
The population coefficients are
\begin{equation}
 \kappa=\E\|DG(p_0)[Z]\|^2,\qquad
 b=\frac12\E D^2G(p_0)[Z,Z].
 \label{eq:path-contamination-coefficients}
\end{equation}
They are finite by Lemma \ref{lem:aligned-path-regularity} and do not depend on $N$.
Equivalently, $DG(p_0)[\delta_y-p_0]$ and
$D^2G(p_0)[\delta_y-p_0,\delta_y-p_0]$ are the first and second
derivatives at $\eta=0$ of
$G((1-\eta)p_0+\eta\delta_y)$. Thus these coefficients include
the response of the fitted clock as well as that of the velocity.
The perturbation changes neither $q_t$ nor the VP reference used
to evaluate error.

Let $Z_1,\ldots,Z_N$ be the independent copies of $Z$ associated
with the training sample and put
$\delta_N=N^{-1}\sum_{i=1}^N Z_i=\widehat p_0-p_0$.
The variables $Z_i$ are centered and bounded in the Hilbert space
$\mathcal E$, and hence
\begin{equation}
 \E\|\delta_N\|_{\mathcal E}^2=O(N^{-1}),\qquad
 \E\|\delta_N\|_{\mathcal E}^4=O(N^{-2}).
 \label{eq:feature-fourth-moment}
\end{equation}
For the fourth moment, expansion of
$\|\sum_i Z_i\|_{\mathcal E}^4$ leaves only index patterns in
which each index appears at least twice; there are $O(N^2)$
such terms, all bounded uniformly.

The segment from $p_0$ to $\widehat p_0$ consists entirely of
probability laws. Lemma \ref{lem:aligned-path-regularity} therefore permits Taylor expansion
through order three on this segment. After expectation the
linear term vanishes, and the quadratic term is $b/N$.
Every mixed-index cubic term contains a centered singleton, so
the cubic expectation is exactly
$\E D^3G(p_0)[Z,Z,Z]/(6N^2)$.
The fourth-order remainder is $O(N^{-2})$ by
\eqref{eq:feature-fourth-moment}. Consequently
\begin{equation}
 \E\widehat V_N=G(p_0)+\frac{b}{N}+O(N^{-2})
 \quad\text{in }L^2(q).
 \label{eq:path-mean-expansion}
\end{equation}

Apply the same argument to the scalar function
$P\mapsto\|G(P)-G(p_0)\|^2$ on probability-law segments.
Its first derivative at $p_0$ is zero and its second derivative
in direction $h$ is $2\|DG(p_0)[h]\|^2$. Thus
\[
 \E\|\widehat V_N-G(p_0)\|^2
 =\frac{\kappa}{N}+O(N^{-2}).
\]
Subtracting
$\|\E\widehat V_N-G(p_0)\|^2=O(N^{-2})$ yields
\[
 \E\|\widehat V_N-\E\widehat V_N\|^2
 =\frac{\kappa}{N}+O(N^{-2}).
\]
These are the asserted mean and variance expansions, with
constants uniform for every integer $N\geq1$.

The exact bias--variance identities in
\eqref{main:eq:path-risk} now give
\begin{equation}
\begin{aligned}
 R_{\mathrm{VP}}(N)
 &=\frac{\kappa_{\mathrm{VP}}}{N}+O(N^{-2}),\\
 R_{\mathrm{FM}}(N)
 &=B+\frac{\kappa_{\mathrm{FM}}
          +2\langle\Delta,b_{\mathrm{FM}}\rangle}{N}
       +O(N^{-2}).
\end{aligned}
 \label{eq:vp-fm-individual-expansions}
\end{equation}
The VP structural discrepancy is zero, so its mean-bias
contribution starts at order $N^{-2}$. For FM, expansion of
$\|\Delta+b_{\mathrm{FM}}/N+O(N^{-2})\|^2$ gives the displayed
interaction term. Combining the two uniform remainders proves
\eqref{main:eq:crossover-summary} with
$D=\kappa_{\mathrm{VP}}-\kappa_{\mathrm{FM}}
-2\langle\Delta,b_{\mathrm{FM}}\rangle$ and some $C>0$.

\emph{Clock invariance.}
Let $r=\gamma(u)$ be a smooth increasing diffeomorphism fixing
$\varepsilon,T$. The transformed density and velocity are
$p[P](\gamma(u),x)$ and
$\gamma'(u)v[P](\gamma(u),x)$, respectively. Its native speed
is $\gamma'(u)a(P,\gamma(u))$, its normalized clock is
$\ell(P,\gamma(u))$, and its inverse clock is
$\gamma^{-1}(\tau(P,t))$. The aligned velocity is therefore
\[
 (\gamma^{-1}\circ\tau)'(t)
 \gamma'(\gamma^{-1}(\tau(P,t)))
 v[P](\tau(P,t),x)
 =\tau'(P,t)v[P](\tau(P,t),x).
\]
This identity holds for every $P$, including empirical and
contaminated laws. Thus $G$, its derivatives, the coefficients,
and the errors are unchanged, with $q_t$ fixed in aligned time.

\emph{Crossover intervals.}
The upper bound on the error difference is negative when
$BN^2-DN+C<0$. If $B>0$, $D>0$, and $D^2>4BC$, this gives
$R_{\mathrm{FM}}(N)<R_{\mathrm{VP}}(N)$ for integers satisfying
\begin{equation}
 \frac{D-\sqrt{D^2-4BC}}{2B}<N<\frac{D+\sqrt{D^2-4BC}}{2B}.
 \label{eq:vp-fm-fm-window}
\end{equation}
The lower bound is positive when $BN^2-DN-C>0$, giving
$R_{\mathrm{VP}}(N)<R_{\mathrm{FM}}(N)$ whenever
\begin{equation}
 N>\frac{D+\sqrt{D^2+4BC}}{2B}.
 \label{eq:vp-fm-vp-window}
 \qedhere
\end{equation}
\end{proof}

\begin{remark}[What the crossover conditions require]
\label{remark:geometric-crossover-conditions}
Neither a native-clock discrepancy nor a native label-variance
ordering guarantees $B>0$ or $D>0$ after alignment. A discrepancy
caused only by reparameterizing the same density--velocity pair
has $B=0$. Likewise, the estimation variances above include
clock estimation, and $D$ also includes the mean-bias interaction.
A certified finite-sample FM advantage therefore requires
$B>0$, $D>0$, $D^2>4BC$, and an integer in
\eqref{eq:vp-fm-fm-window}. The constants are for a fixed
truncated interval and compact clean-data set; they need not
remain bounded if these assumptions vary so that a native speed
approaches zero.
\end{remark}

\section{Label Noise and Linear-Regression Estimation}
\label{app:label-noise}
\label{app:linear-estimation-proof}

This appendix proves the regression statement in Eq.
\ref{main:eq:label-noise-estimation} using the same notation and
the same training and test law.
\begin{proposition}[Label noise and first-order estimation error]
\label{prop:linear-estimation-coefficient}
Let $(X,Y)$ be a regression pair with $Y\in\mathbb R^d$ and
$\E\|Y\|^2<\infty$. Assume that each coordinate of
$v(x)=\E[Y\mid X=x]$ lies in the span of $r$ fixed features
$\phi(x)\in\mathbb R^r$, with
\[
 \E[\phi(X)\phi(X)^\top]=I_r,
 \qquad
 \E[\|Y-v(X)\|^2\|\phi(X)\|^2]<\infty.
\]
Let $\widehat v_N$ be least squares in this feature span from
$N$ iid copies $(X_i,Y_i)$, taking the minimum-norm solution
when it is not unique. Use $(X,Y)$ as an independent test pair
and assume the mean-square linearization
\[
 \E\left\|
 \widehat v_N(X)-v(X)-\frac1N\sum_{i=1}^N
 \phi(X)^\top\phi(X_i)\bigl(Y_i-v(X_i)\bigr)
 \right\|^2=o(N^{-1}).
\]
Then
\begin{equation}
 \E\|\widehat v_N(X)-v(X)\|^2
 =\frac{\E[\|Y-v(X)\|^2\|\phi(X)\|^2]}{N}
   +o(N^{-1}).
 \label{eq:linear-risk}
\end{equation}
If $\E[\|Y-v(X)\|^2\mid X]$ is constant almost surely, then
\begin{equation}
 \E\|\widehat v_N(X)-v(X)\|^2
 =\frac{r\,\E\|Y-v(X)\|^2}{N}+o(N^{-1}).
 \label{eq:homoscedastic}
\end{equation}
\end{proposition}

\begin{proof}
Since $\E[Y_i-v(X_i)\mid X_i]=0$, conditioning on the test input
and using independence eliminates all cross terms between
distinct training observations. Feature normalization gives
\[
 \E\!\left[(\phi(X)^\top\phi(X_1))^2\mid X_1\right]
 =\|\phi(X_1)\|^2.
\]
Consequently the leading empirical sum has the exact mean square
\[
 \E\left\|\frac1N\sum_{i=1}^N
 \phi(X)^\top\phi(X_i)(Y_i-v(X_i))\right\|^2
 =\frac{\E[\|Y-v(X)\|^2\|\phi(X)\|^2]}{N}.
\]
The assumed remainder has mean square $o(N^{-1})$, and its
cross term with this sum is $o(N^{-1})$ by Cauchy--Schwarz.
This proves~\eqref{eq:linear-risk}. If the conditional label
variance is constant, condition first on $X$ and use
$\E\|\phi(X)\|^2=\operatorname{Tr}(I_r)=r$ to obtain
\eqref{eq:homoscedastic}.
\end{proof}
Thus label noise is weighted by $\|\phi(X)\|^2$ unless its
conditional variance is constant. The mean-square linearization
is an explicit assumption: the central limit theorem alone does
not justify the error expansion.
\section{Compactly Supported Data Experiment Details}
\label{app:compact-experiment-details}

\subsection{Distribution, estimators, and evaluation}

The main experiment uses
\begin{equation}
p_0 = \sum_{j=0}^{8} w_j \delta_{x_j},
\qquad
x_j = -1 + \frac{j}{4},
\qquad
w_j =
\frac{\exp(-8x_j^2)}
{\sum_{k=0}^{8}\exp(-8x_k^2)}.
\end{equation}
The distribution is supported on $[-1,1]$, satisfying the compact-support assumption without requiring a continuous density. For native time $r\in[\epsilon,T]=[0.2,0.8]$, the corrupted marginals are
\begin{equation}
\begin{aligned}
    p_{\mathrm{VP}}(r,x)
    &=
    \sum_j w_j
    \varphi_{\sigma(r)^2}
    \bigl(x-\alpha(r)x_j\bigr), \\
    p_{\mathrm{FM}}(r,x)
    &=
    \sum_j w_j
    \varphi_{r^2}
    \bigl(x-(1-r)x_j\bigr),
\end{aligned}
\end{equation}
where $\varphi_{s^2}$ denotes the centered Gaussian density with variance $s^2$, and $\sigma(r)^2 = 1-\alpha(r)^2$. These are exact finite Gaussian mixtures. Given $N$ observations, let $\widehat{w}_j$ denote their empirical frequencies. The estimators replace $w_j$ by $\widehat{w}_j$ in the Gaussian-kernel conditional means of Section \ref{main:sec:setup}. Specifically,
\begin{equation}
\widehat{m}_A(r,x)
=
\frac{
\sum_j \widehat{w}_j x_j
\varphi_{s_A(r)^2}\bigl(x-\mu_A(r)x_j\bigr)
}{
\sum_j \widehat{w}_j
\varphi_{s_A(r)^2}\bigl(x-\mu_A(r)x_j\bigr)
},
\end{equation}
where $(\mu_{\mathrm{VP}},s_{\mathrm{VP}})
= (\alpha,\sigma)$ and $(\mu_{\mathrm{FM}},s_{\mathrm{FM}}) = (1-r,r)$.  The native estimated velocities are
\begin{equation}
\begin{aligned}
\widehat{v}_{\mathrm{VP},N}(r,x) &=
\frac{\beta(r)\alpha(r)}
{2\sigma(r)^2}
(\alpha(r)x-\widehat{m}_{\mathrm{VP}}(r,x)),\\
\widehat{v}_{\mathrm{FM},N}(r,x) &= \frac{x-\widehat{m}_{\mathrm{FM}}(r,x)}{r}.
\end{aligned}
\end{equation}
Each fitted velocity is aligned using its own empirical marginal, speed, and inverse clock. The evaluation law is fixed independently of the training sample: $q_t = p_{\mathrm{FM}}\bigl(\tau_{\mathrm{FM}}(t),\cdot\bigr)$, where $\tau_{\mathrm{FM}}$ is the population inverse clock. Both risks use the aligned population VP field as their reference. The experiment therefore compares aligned field errors.

\subsection{Schedule and numerical implementation}

On the comparison interval, define $S(r)=\nu(1-r)^2+r^2, \nu=\frac{1}{16}$. The VP coefficients are
\begin{equation}
\alpha(r)^2
=
\frac{1-S(r)}{1-\nu},
\qquad
\beta(r)
=
\frac{2(1+\nu)r-2\nu}{1-S(r)}.
\end{equation}

The parameter $\nu$ specifies the schedule; it is not identified with the variance of the atomic distribution. To define a positive schedule from time zero, the implementation smoothly joins a positive constant to this schedule over $[0.18,0.2]$. The constant is chosen so that $\int_0^\epsilon \beta(r)\,dr = -\log \alpha(\epsilon)^2$. Thus the corruption coefficients on $[\epsilon,T]$ are consistent with the forward VP process. We use $N\in
\{16,64,256,1024,4096,8192,16384,65536\}$ and $2048$ independent repetitions per sample size. Each repetition draws multinomial atom counts, which is equivalent to drawing $N$ independent observations from $p_0$. The same counts are used for VP-DSM and FM, giving a paired comparison.

Gaussian-kernel conditional means are evaluated directly. The main numerical resolution uses $513$ native time nodes, $96$ aligned-time quadrature nodes, and $80$ Gaussian quadrature nodes per component. Native time clock integrals use cumulative Simpson integration, and monotone interpolation is used to invert the clocks. Gaussian augmentation introduces no additional Monte Carlo sampling; the remaining integration is numerical. Refining the time grid and quadrature changed the risks by at most $3.64\times10^{-7}$ across four fixed empirical laws, while varying the coefficient perturbation step changed the predicted crossing from $9456.4$ to $9454.4$. 

Uncertainty is calculated from the paired per-repetition risk differences. The reported intervals use a Student-$t$ critical value with a Bonferroni correction over the sample sizes within each experiment family. They are approximate simultaneous $95\%$ sampling intervals.

\subsection{Sensitivity to the experimental setup}

\begin{figure}[h]
    \centering
    \includesvg[width=0.8\linewidth]{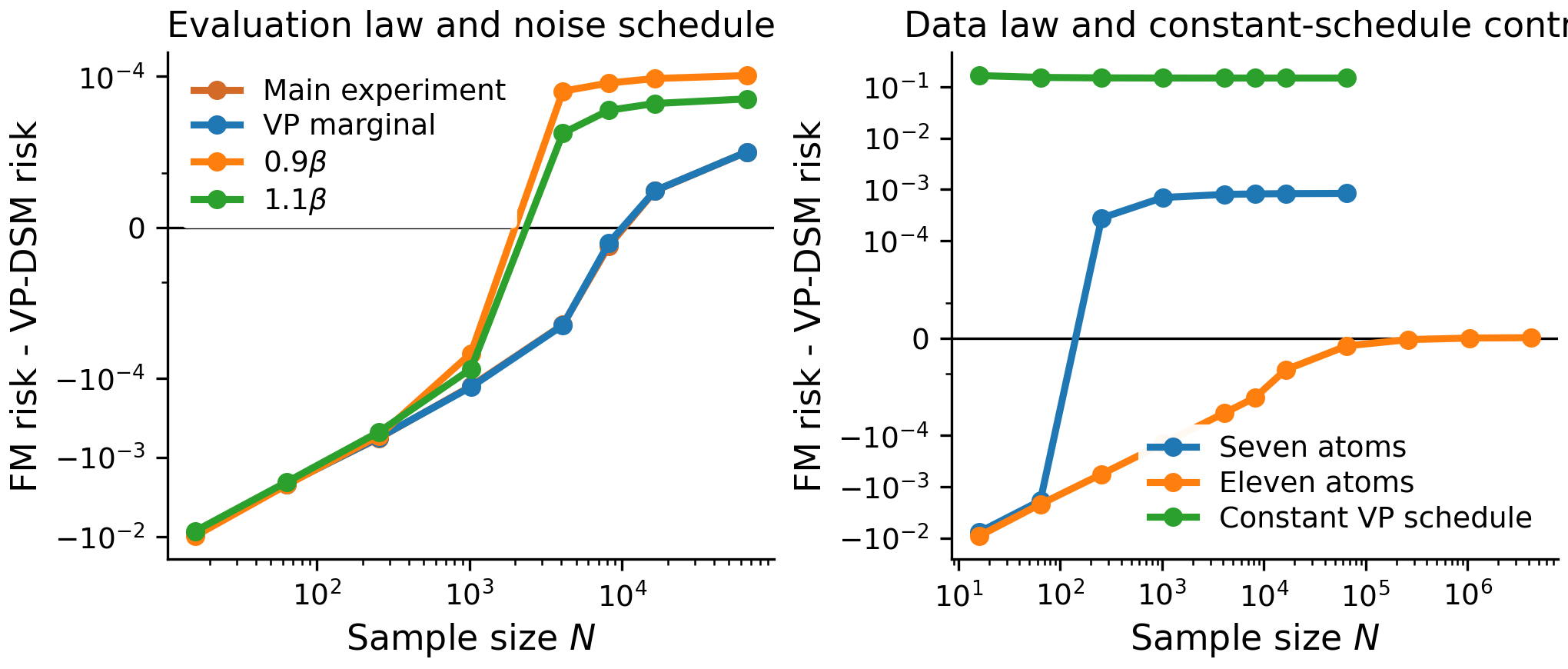}
    \caption{Negative values favor FM and positive values favor VP-DSM. Each family uses its own population reference and a fixed evaluation law across training repetitions. Curves join sampled values and do not identify exact crossing locations. Sampling intervals are recorded in the accompanying results files.}
    \label{fig:robustness}
\end{figure}

Figure \ref{fig:robustness} examines changes to the evaluation law, schedule, and clean data distribution. First, the evaluation law is replaced by the population VP marginal at its aligned time. Second, the VP schedule is multiplied by $0.9$ or $1.1$, with $\alpha$ changed consistently. Third, the clean law is replaced by seven or eleven equally spaced atoms on $[-1,1]$, retaining weights proportional to $\exp(-8x^2)$.  Changing the atom count changes the distribution itself; it is not a numerical quadrature refinement. A constant schedule $\beta(r)=4$ is included as a separate control.

The VP-marginal evaluation retains the observed change in ordering between $N=8192$ and $16384$. For both schedule perturbations, the estimated difference changes sign between $N=1024$ and $4096$. The seven-atom distribution changes sign between $N=64$ and $256$. For eleven atoms, we additionally evaluate $N=262144, 1048576, 4194304$. The point estimates change sign between the last two sample sizes, although the difference at $N=1048576$ is close to zero. Under the constant-schedule control, VP-DSM has lower estimated risk at every tested sample size.

\section{Gaussian Mixture Formulas and Population Diagnostics}
\label{app:gaussian-derivations}

This appendix supplies the analytic fields and label variances used by the Gaussian mixture experiments. FM uses independent endpoints $\bar X_0\sim p_0$ and $\bar X_1\sim p_1$, the interpolant $\bar X_t=(1-t)\bar X_0+t\bar X_1$, and label $u_t=\bar X_1-\bar X_0$. These native time diagnostics are distinct from the aligned comparison in Proposition~\ref{thm:vp-fm-crossover}.

\subsection{Independent endpoints: FM field and label variance}

Write the endpoint mixtures as
\begin{equation}
  \bar X_0\sim\sum_{k=1}^K\pi_k^0
  \mathcal N(\mu_k^0,\Sigma_k^0),
  \qquad
  \bar X_1\sim\sum_{\ell=1}^L\pi_\ell^1
  \mathcal N(\mu_\ell^1,\Sigma_\ell^1).
  \label{eq:mixture-endpoints}
\end{equation}
Weights are nonnegative, each set sums to one, and covariances are positive definite. Brownian noising gives $L=K$, $\pi_\ell^1=\pi_\ell^0$, $\mu_\ell^1=\mu_\ell^0$, and $\Sigma_\ell^1=\Sigma_\ell^0+2I_d$. For endpoint-component pair $(k,\ell)$,
\begin{equation}
  m_{k\ell}(t)
  =(1-t)\mu_k^0+t\mu_\ell^1,
  \qquad
  S_{k\ell}(t)
  =(1-t)^2\Sigma_k^0+t^2\Sigma_\ell^1.
  \label{eq:pair-moments}
\end{equation}
Writing $\phi_d(x;m,S)$ for a Gaussian density, the marginal density and posterior pair probabilities are
\begin{equation}
\begin{aligned}
 \pFM(t,x)&=\sum_{k,\ell}\pi_k^0\pi_\ell^1
                  \phi_d(x;m_{k\ell}(t),S_{k\ell}(t)),\qquad
 r_{k\ell}(t,x)&=
 \frac{\pi_k^0\pi_\ell^1\phi_d(x;m_{k\ell}(t),S_{k\ell}(t))}
      {\pFM(t,x)}.
\end{aligned}
\label{eq:fm-mixture-density}
\end{equation}
Set $A_{k\ell}(t)=t\Sigma_\ell^1-(1-t)\Sigma_k^0$. Gaussian conditioning of the endpoint difference gives
\begin{equation}
\begin{aligned}
 d_{k\ell}(t,x)
 &=\mu_\ell^1-\mu_k^0+
 A_{k\ell}(t)S_{k\ell}(t)^{-1}(x-m_{k\ell}(t)),\\
 \vFM(t,x)&=\sum_{k,\ell}
                       r_{k\ell}(t,x)d_{k\ell}(t,x).
\end{aligned}
\label{eq:mixture-fm-velocity}
\end{equation}
The conditional covariance within a component pair is
\begin{equation}
  \operatorname{Cov}(u_t\mid\bar X_t=x,k,\ell)
  =
    \Sigma_k^0+\Sigma_\ell^1
    -A_{k\ell}(t)S_{k\ell}(t)^{-1}A_{k\ell}(t)^\top .
  \label{eq:within-pair-covariance}
\end{equation}
For vector labels, conditional variance denotes the trace of conditional covariance. Averaging over the pair posterior and applying total variance yields the native, uniformly time-integrated label constant
\begin{equation}
\begin{aligned}
 \CFM
 &=\int_\varepsilon^1
 \Bigg\{
 \underbrace{\sum_{k,\ell}\pi_k^0\pi_\ell^1
 \Tr\!\left[\Sigma_k^0+\Sigma_\ell^1
          -A_{k\ell}S_{k\ell}^{-1}A_{k\ell}^\top\right]}
 _{\text{within-pair uncertainty}} +
 \underbrace{\E_{\bar X_t}\!\left[
 \sum_{k,\ell}r_{k\ell}\norm{d_{k\ell}}^2
 -\norm{\sum_{k,\ell}r_{k\ell}d_{k\ell}}^2
 \right]}_{\text{between-pair uncertainty}}
 \Bigg\}\dd t .
\end{aligned}
\label{eq:cfm-closed}
\end{equation}
Suppressed arguments are $(t,\bar X_t)$ for $r_{k\ell},d_{k\ell}$ and $t$ for the matrices. Both contributions are nonnegative; the between-pair term measures uncertainty about the endpoint-component pair after observing the interpolated state.

\subsection{Symmetric Brownian mixture: DSM variance and cutoff}

For the Gaussian mixture experiment outlined in Section \ref{main:sec:gaussian-case-study}, let $p_0=\tfrac12\mathcal N(-m,\sigma_0^2)+\tfrac12\mathcal N(m,\sigma_0^2)$ and $X_t=X_0+\sqrt{2t}\,Z$, where $Z\sim\mathcal N(0,1)$ is independent. Writing $\phi=\phi_1$ and $\sigma_t^2=\sigma_0^2+2t$, define
\begin{equation}
\begin{aligned}
 p_t(x)&=\tfrac12\phi(x;-m,\sigma_t^2)
           +\tfrac12\phi(x;m,\sigma_t^2),\\
 \rho(t,x)&=\mathbb P(+\mid X_t=x)
              =\bigl(1+e^{-2mx/\sigma_t^2}\bigr)^{-1},\\
 \vpf(t,x)&=-\partial_x\log p_t(x)
              =\frac{x-m(2\rho(t,x)-1)}{\sigma_t^2}.
\end{aligned}
\end{equation}
The score label is $Y_t=(X_0-X_t)/(2t)$. Within either component, the conditional variance of $X_0$ is $2t\sigma_0^2/\sigma_t^2$, and its two conditional component means differ by $4tm/\sigma_t^2$. Total variance, divided by $4t^2$, therefore gives
\begin{equation}
  \Var(Y_t\mid X_t=x)
  =
  \frac{\sigma_0^2}{2t\sigma_t^2}
  +
  \rho(t,x)(1-\rho(t,x))
  \frac{4m^2}{\sigma_t^4}.
  \label{eq:dsm-mixture-variance}
\end{equation}
Thus $\CDSM=\int_\varepsilon^1\E_{p_t}\Var(Y_t\mid X_t)\dd t$ separates within-component denoising uncertainty from between-component uncertainty. Its within-component term is
\begin{equation}
  \int_\varepsilon^1
  \frac{\sigma_0^2}{2t(\sigma_0^2+2t)}\dd t
  =
  \frac{1}{2}
  \log\!\left[
    \frac{\sigma_0^2+2\varepsilon}
         {\varepsilon(\sigma_0^2+2)}
  \right].
  \label{eq:dsm-within-exact}
\end{equation}
The logarithmic divergence concerns this score target and uniform time integral. Conversion to Brownian probability-flow velocity changes only the sign, leaving the variance unchanged; other target parameterizations or time weights need not have the same cutoff dependence. The FM formulas apply to the four endpoint-component pairs, whose endpoint variances are $\sigma_0^2$ and $\sigma_0^2+2$. In particular, $p_1$ remains a data-dependent mixture.

\subsection{Population integrals and native time path diagnostics}

\begin{figure}[h]
  \centering
  \begin{subfigure}{0.85\linewidth}
    \safegraphic[width=\linewidth]{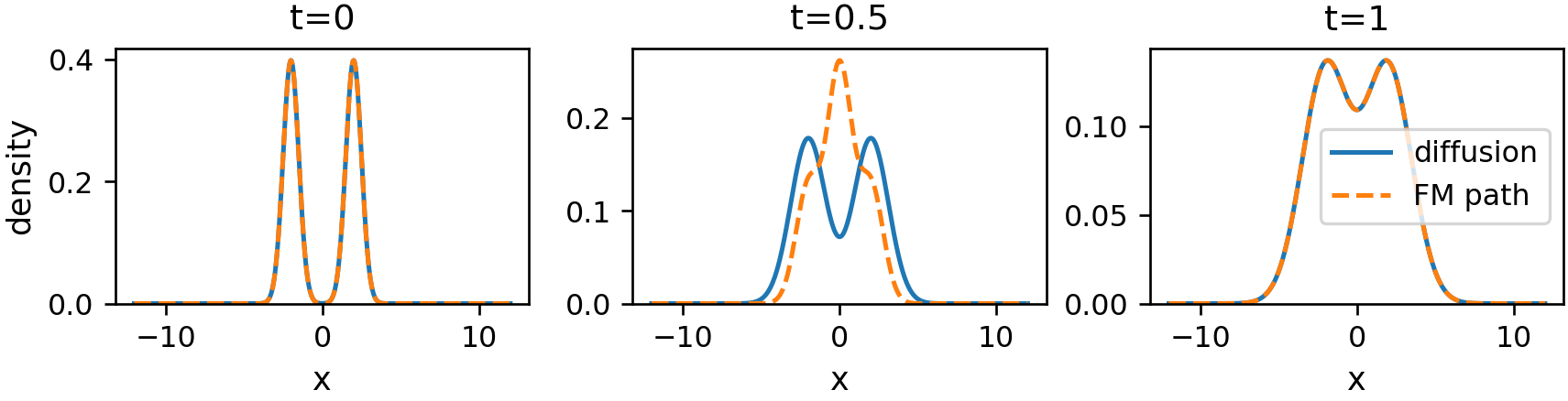}
    \caption{Reference and independent-endpoint FM marginals.}
  \end{subfigure}
  \begin{subfigure}{0.85\linewidth}
    \safegraphic[width=\linewidth]{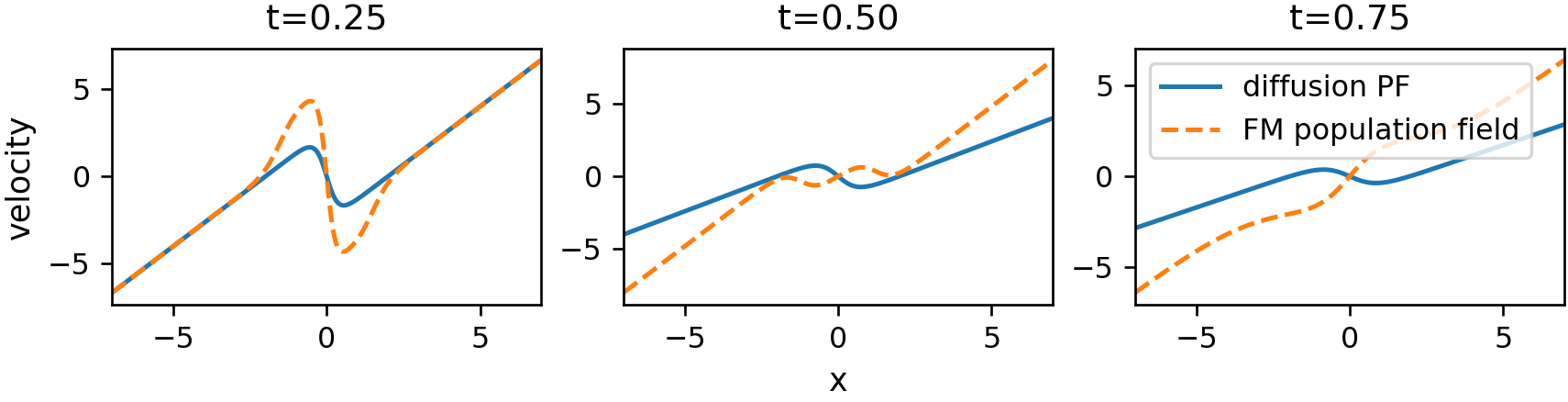}
    \caption{Corresponding population velocity fields.}
  \end{subfigure}
      \caption{Native time marginal and field geometry in the symmetric Gaussian mixture. (a) Brownian and independent-endpoint FM densities. (b) Corresponding population field velocities. The paths have the same prescribed endpoint marginals but differ at intermediate times.}
  \label{app:fig:path-geometry}
\end{figure}

The population study uses $m=2$ and $\sigma_0=0.5$. We evaluate the conditional label variances and native time field discrepancy using a dense spatial grid and a geometrically refined time grid near $t=0$. The discrepancy $\BFM(q)$ is evaluated under either the FM or Brownian marginal, as described in Section~\ref{main:sec:gaussian-case-study}. Each quantity uses the same interval $[\varepsilon,1]$; Table~\ref{app:tab:cutoff} reports $\varepsilon\in\{10^{-3},10^{-5},10^{-7}\}$. The refinement resolves the DSM integrand's $1/(2t)$ behavior. The label noise ordering reverses between $\epsilon = 10^{-5}$ and $10^{-7}$, while the native time discrepancies change little over these cutoffs. The marginal and velocity field comparisons in Figure~\ref{app:fig:path-geometry} show that independent-endpoint FM follows a different intermediate path from the Brownian reference, despite having the same prescribed endpoint distributions.

\begin{table}[h]
  \caption{Population integrals for the symmetric Gaussian mixture. DSM and FM label constants use their native paths, while native time structural bias is reported under both the FM interpolation path and the common Brownian reference path. All quantities are integrated over $[\varepsilon,T]$ using refined quadrature.}
  \label{app:tab:cutoff}
  \centering
  \small
  \begin{tabular}{@{}lrrr@{}}
    \toprule
    Population integral
      & $\varepsilon=10^{-3}$
      & $\varepsilon=10^{-5}$
      & $\varepsilon=10^{-7}$ \\
    \midrule
    DSM within        & 2.359 & 4.658 & 6.960 \\
    DSM between       & 0.221 & 0.221 & 0.221 \\
    $\CDSM$           & 2.580 & 4.878 & 7.181 \\
    \addlinespace
    FM within         & 1.176 & 1.178 & 1.178 \\
    FM between        & 5.595 & 5.599 & 5.599 \\
    $\CFM$            & 6.771 & 6.777 & 6.777 \\
    \addlinespace
    $\BFM(\pFM)$      & 2.651 & 2.661 & 2.661 \\
    $\BFM(p)$         & 2.748 & 2.758 & 2.758 \\
    \bottomrule
  \end{tabular}
\end{table}

\section{Experimental Protocols}
\label{app:sec:protocols}

\subsection{Finite-sample Gaussian regression}
\label{app:protocol-gaussian}

We use the Gaussian mixture and Brownian reference from Section \ref{main:sec:gaussian-case-study}. The sample sizes are $N\in\{256,512,1024,2048,4096,8192,16384\}$ with ten seeds. Here $N$ counts sampled regression observations, not the clean observations used to construct the empirical conditional means in Section \ref{main:sec:setup}. Within each seed, DSM and FM use independent training data but share the same feature map and regularization. 

The feature map contains 256 random Fourier features of $(x/4,2t-1)$ with length scale $0.6$, together with an intercept, the two coordinates, their squares, and their product. The ridge coefficient is $10^{-5}$; the intercept and two linear coordinates use one tenth of this penalty. Training times are uniform on $[10^{-3},1]$. DSM uses the velocity label $(X_t - X_0)/(2t)$, since the Brownian probability flow velocity is the negative score. FM uses independent endpoints and label $\bar X_1 - \bar X_0$. Both training and evaluation use native time.

Each fitted field is evaluated on $10000$ independently sampled states per seed and evaluation law. We measure error to each method's population field under its native marginal, and error to the common Brownian reference field under $p_t$. The exact mixture formulas provide $\vpf$ and $\vFM$. On each reference-path evaluation point,
\begin{equation}
  \norm{\widehat v_{\fm}-\vpf}^2
  =\norm{\widehat v_{\fm}-\vFM}^2
   +\norm{\vFM-\vpf}^2
   +2\inner{\widehat v_{\fm}-\vFM}{\vFM-\vpf}
\end{equation}
is averaged directly, so the reported estimation error, structural bias, and cross terms use the same Monte Carlo sample. The estimation error term includes both the estimator variance and the squared mean estimation error. 

\subsection{Evaluation on rare mixture components}
\label{app:protocol-long-tail}

This experiment examines whether average reference field error conceals larger errors on rare components. The data distribution has eight Gaussian components with equally spaced centers on a circle of radius $4$ and common covariance $0.55^2I_2$. The balanced and imbalanced conditions differ only in the weights given in Equation \ref{main:eq:long-tail-weights}. Here \enquote{imbalanced} refers to unequal component frequencies; the two rare components together have probability $0.04$.

The reference is Brownian diffusion with $T=1$. FM connects the clean law to the corresponding Brownian terminal law. Training uses $N\in\{1000,2000,4000,8000,16000\}$ regression observations, ten seeds, times uniform on $[10^{-2},1]$, and ridge coefficient $2\times10^{-5}$. Both methods use the same feature map within each seed. 

The features comprise  an intercept and the coordinates $(x_1/4, x_2/4, 2t-1)$, 160 random Fourier features with length scale $0.7$, and 49 spatial Gaussian radial basis functions together with their products with $2t - 1$. The radial centers form a $7\times7$ grid on $[-1.35, 1.35]^2$ in the scaled spatial coordinates, with width $0.28$. 

\paragraph{Evaluation.} Each evaluation measure uses $5000$ independently sampled states and times per seed. Natural evaluation samples source components according to their mixture weights. Mode-balanced evaluation samples all eight components uniformly; rare-only and common-only evaluations instead draw components uniformly within the corresponding subsets. The fitted models and reference field remain unchanged when the evaluation measure changes. Confidence intervals are the across-seed mean plus or minus $1.96$ times its standard error.

\begin{figure}[h]
  \centering
  \begin{subfigure}{0.84\linewidth}
    \centering
    \safegraphic[width=\linewidth]{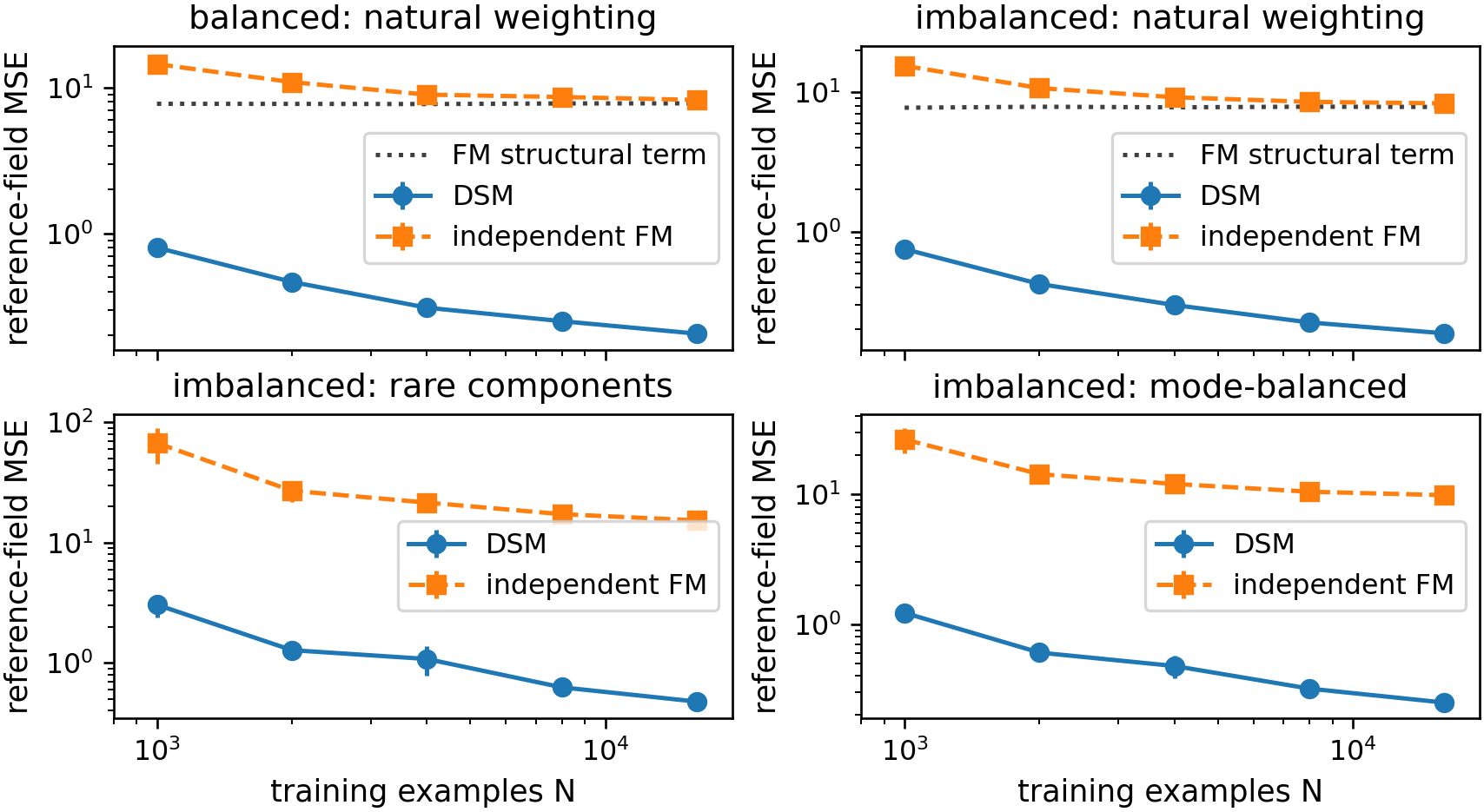}
    \caption{Sample-size scaling of the field errors.}
    \label{app:fig:long-tail-scaling}
  \end{subfigure}

  \begin{subfigure}{0.84\linewidth}
    \centering
    \safegraphic[width=\linewidth]{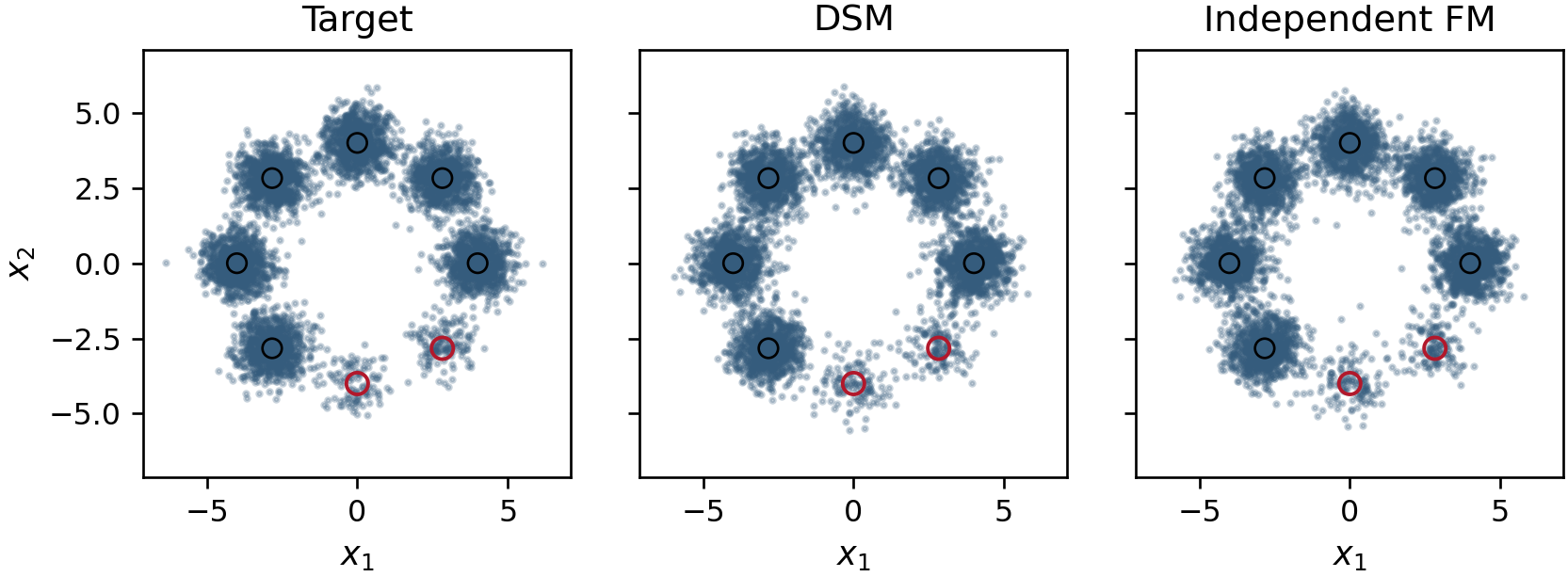}
    \caption{Matched-seed neural capacity check at $N=16000$.}
    \label{app:fig:long-tail-samples}
  \end{subfigure}
  \caption{Field errors in the eight-component Gaussian experiment. (a) Ten-seed finite-feature field errors with normal-approximation 95\% CIs; the bottom row isolates rare-only and mode-balanced error, and the dotted line estimates independent FM field structural bias under $p_t$. (b) Matched-seed neural capacity check for the imbalanced condition; red circles mark the two rare component centers. Only component weights differ between the balanced and imbalanced conditions.}
  \label{app:fig:long-tail}
\end{figure}

\paragraph{Results.} Figure~\ref{app:fig:long-tail-scaling} shows the dependence on sample size. For the imbalanced condition at $N=16000$, DSM error is $0.187\pm0.007$, under natural evaluation and $0.250\pm0.007$ under mode-balanced evaluation. Its rare-component error is $0.477\pm0.024$, compared with $0.174\pm0.005$ on common components. FM also has larger error on rare components: $15.312\pm0.562$ versus $8.031\pm0.114$. Thus natural weighting gives limited influence to regions where both fitted methods have substantially larger reference field errors. Much of FM's total reference error is due to structural bias: under the natural $p_t$-weighted reference measure, $\BFM(p)=7.815\pm0.047$, estimation error is $1.379$ and the mean cross term is $-0.898$.

At $N=16000$, finite-feature endpoint diagnostics use 1500 generated samples per seed and a 64 step midpoint integrator. Nearest-center assignments define sector masses; the \enquote{Outside 95\%} statistic measures the fraction outside the $95\%$ component balls. Sliced $W_2$ uses 64 independently sampled directions. The separate single-seed neural check uses a four-layer, width-256 SiLU network and a 128-step midpoint sampler. The population field controls also use 128 midpoint steps. 

\begin{table}[h]
    \centering
    \caption{Imbalanced finite-feature experiment at $N=16000$ (mean $\pm$ normal-approximation 95\% CI over ten seeds). Native MSE uses each method's population field and native marginal; reference and rare-component MSE use the common Brownian reference field. Rare-sector mass is the fraction of generated samples assigned to either rare center by nearest-center assignment.}
    \begin{tabular}{@{}lrrrrrr@{}}
      \toprule
      Method & Native MSE & Reference MSE & Rare MSE
       & Rare sector mass & Outside 95\% & Sliced $W_2$\\
        \midrule
        DSM
          & $.187\pm.007$
          & $.187\pm.007$
          & $.477\pm.024$
          & $.0436\pm.0037$
          & $.126\pm.007$
          & $.203\pm.040$\\
        Indep. FM
          & $1.400\pm.037$
          & $8.296\pm.118$
          & $15.312\pm.562$
          & $.0417\pm.0053$
          & $.145\pm.005$
          & $.221\pm.042$\\
      \bottomrule
    \end{tabular}
    \label{app:tab:long-tail}
\end{table}    

\begin{figure}[h]
  \centering
  \safegraphic[width=0.98\linewidth]
    {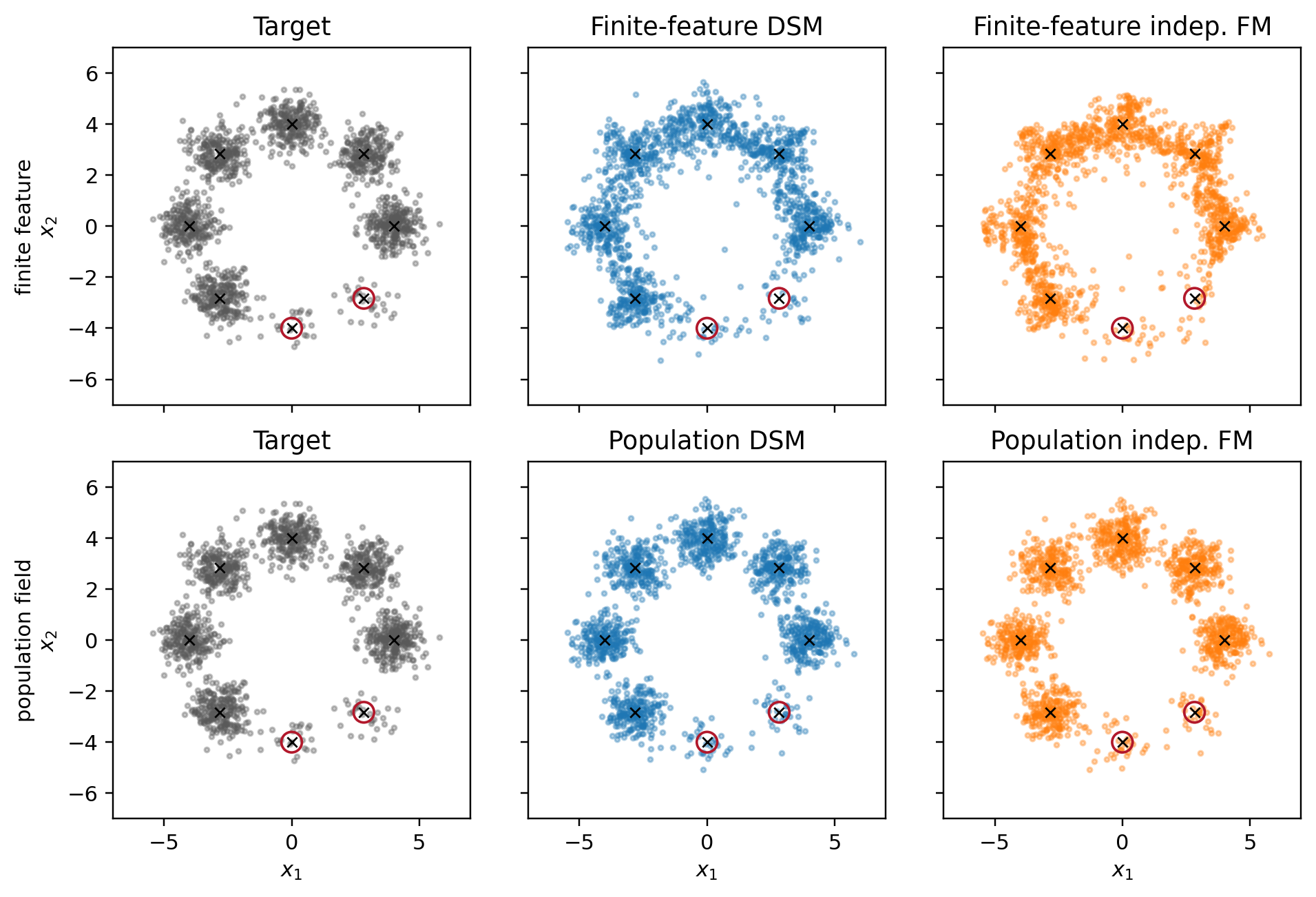}
  \caption{Finite-feature and population-field endpoint controls for the imbalanced mixture. The upper row shows representative $N=16000$ finite-feature samples; the lower row integrates the analytic DSM and independent-FM population fields. Both population fields produce clusters with concentration similar to that of the target samples. The comparison illustrates how fitted field sampling can produce diffuse clusters even when the corresponding population fields recover concentrated endpoint samples.}
  \label{app:fig:long-tail-population-control}
\end{figure}

\paragraph{Endpoint behavior.} Figure~\ref{app:fig:long-tail-samples} shows the separate single-seed neural comparison, while Table~\ref{app:tab:long-tail} summarizes the ten-seed finite-feature results. In the neural comparison, both methods produce concentrated clusters with probability mass near the rare components close to that in the target sample. The finite-feature results show that nearest-center rare-sector mass can be close to target even when samples are more diffuse, so the mass assigned to each component and the concentration around its center should be assessed separately. Figure \ref{app:fig:long-tail-population-control} further compares fitted-field samples with samples obtained by integrating the exact population fields. Both population fields produce separated clusters, despite their different intermediate paths and reference field errors. These observations illustrate the distinction between native time structural bias and endpoint sample quality.

\subsection{Neural experiments on MNIST and CIFAR-10}
\label{app:mnist-details}

\paragraph{Data.} MNIST \citep{lecun1998gradient} contains grayscale images of handwritten digits, with resolution $28\times28$, $60000$ training images, and $10000$ test images. CIFAR-10 \citep{krizhevsky2009learning} contains $32\times32$ RGB images from ten object classes, with $50000$ training images and $10000$ test images. We use the standard training and test splits. For each repetition, we draw a training subset of $N\in\{32, 64, 128\}$ images. Evaluation images are drawn from the held-out test split. Pixel values are scaled to $[-1,1]$, and class labels are not used. Within each training repetition, the methods use the same training subset, initial network parameters, and architecture, with $5000$ optimization steps per fit. Architectures and VP schedules differ between datasets. 

\paragraph{Time alignment.} For aligned time $t \in [0, 1]$, let $\tau_{\mathrm{VP}}$ be the population VP inverse clock. The shared reference state and velocity label are 
\begin{equation}
    \begin{aligned}
        \widetilde X_t &= \alpha(\tau_{\mathrm{VP}}(t))X_0 + \sigma(\tau_{\mathrm{VP}}(t))Z, \\
        \widetilde Y_t &= -\frac{\tau_{\mathrm{VP}}'(t)\beta(\tau_{\mathrm{VP}}(t))}{2}\left(\widetilde X_t - \frac{Z}{\sigma(\tau_{\mathrm{VP}}(t))}\right).
    \end{aligned}
\end{equation}
Then $\E[\widetilde Y_t \mid t, \widetilde X_t] = V_{\mathrm{pf}}(t, \widetilde X_t)$. Each fitted field uses its own inverse clock:
\begin{equation}
    \widehat V_{A, N}(t, x)=\widehat\tau_{A,N}'(t)\, \widehat v_{A, N}(\widehat\tau_{A, N}(t),x)\qquad A\in\{\mathrm{VP}, \mathrm{FM}\}.
\end{equation}

\paragraph{MNIST.}
Both methods use the same U-Net architecture \citep{ronneberger2015unet}, with encoder widths $(32, 64, 128, 256, 256)$, time concatenated as an additional image channel, and a decoder with skip connections. Convolutional blocks use group normalization and SiLU activations, and the output has the original image dimensions. The VP model predicts noise using $\beta(r)=0.1 + 19.9r$; its squared noise prediction residual is weighted by $\beta(r)^2/(4\sigma(r)^2)$, giving squared error in probability flow velocity units. The aligned fitted forward velocity is
\begin{equation}
    \widehat V_{\mathrm{VP}, N}(t, x) =-\frac{\widehat\tau_{\mathrm{VP}, N}'(t)\beta(\widehat\tau_{\mathrm{VP}, N}(t))}{2}\left(x - \frac{\epsilon_{\theta, N}(\widehat \tau_{\mathrm{VP},N}(t),x)}{\sigma(\widehat\tau_{\mathrm{VP},N}(t))}\right).
\end{equation}
The FM network uses time $s$ from noise to data, with $\bar X_s = (1-s)Z + sX_0, U_s=X_0 - Z$ and $s$ uniform on $[0, 1]$. If $g_{\theta,N}(s,x)$ is its fitted output, the conversion to the data-to-noise direction followed by alignment gives the velocity used for evaluation
\begin{equation}
    \widehat V_{\mathrm{FM}, N}(t,x)=-\widehat\tau_{\mathrm{FM}, N}'(t)\, g_{\theta, N}\bigl(1-\widehat\tau_{\mathrm{FM},N}(t),x\bigr).
\end{equation}

\paragraph{CIFAR-10.} Both methods use the same time-conditioned residual U-Net and predict velocity directly in the data-to-noise direction. They use group normalization, SiLU activations, skip connections, and attention at spatial resolutions $16\times16$ and $4\times4$. The native VP schedule is
\begin{equation}
    \alpha(r)=\cos(\pi r/2), \quad \sigma(r)=\sin(\pi r/2), \quad \beta(r)=\pi\tan(\pi r/2).
\end{equation}
VP training uses state $X_r=\alpha(r)X_0 + \sigma(r)Z$ and label $\alpha'(r)X_0+\sigma'(r)Z$. This is the DSM label in probability flow velocity units, as in Proposition \ref{prop:vp-path-equivalence}. Independent FM uses state $(1-r)X_0 + rZ$ and label $Z - X_0$. Both predictions are expressed in aligned velocity units, including the multiplier $\widehat\tau_{A,N}'(t)$.

\paragraph{Training and computation.} For each $N$, we use five paired training repetitions for MNIST and three for CIFAR-10. MNIST uses Adam with learning rate $2\times10^{-4}$. Its effective batch size is 32 at $N=32$ and 64 at $N=64,128$; evaluation uses the final trained parameters. CIFAR-10 uses AdamW with zero weight decay, batch size 32, and a learning rate increased linearly to $2\times10^{-4}$ over the first 500 steps and held constant thereafter. Its U-Net has base width 32 and dropout probability $0.1$. Evaluation uses an exponential moving average of the parameters with decay $0.99$. Both methods use gradient clipping at 1. The saved training environments record PyTorch 2.1.0, NumPy 1.26.4, and the Apple MPS backend. 

\paragraph{Shared reference evaluation.} For each dataset, we sample aligned time $t$ uniformly on $[0, 1]$ and use the shared state and label $(\widetilde X_t, \widetilde Y_t)$. The evaluation law is $q_t=p_{\mathrm{VP}}\bigl(\tau_{\mathrm{VP}}(t),\cdot\bigr)$. The population VP reference clock and the evaluation family remain fixed across training repetitions. Each fitted field uses its own clock, while both are evaluated at the same $(t, \widetilde X_t)$. Each repetition evaluates 2048 images sampled with replacement from the test split, using four independent time/noise draws per sample. Errors are averaged over scalar image entries:
\[
\|z\|_{\mathrm{pix}}^2=\frac{\|z\|^2}{d},\qquad d = \begin{cases}
    784,&\text{MNIST},\\
    3072,&\text{CIFAR-10}.
\end{cases}
\]
Thus the CIFAR-10 normalization includes the three color channels. Since $\E[\widetilde Y_t\mid t, \widetilde X_t]=V_{\mathrm{pf}}(t, \widetilde X_t)$, evaluation independent of the fitted models and their clocks gives
\begin{equation}
    \begin{aligned}
        \E\!\left[
        \|\widehat V_{\mathrm{FM},N}-\widetilde Y_t\|_{\mathrm{pix}}^2 - \|\widehat V_{\mathrm{VP},N}-\widetilde Y_t\|_{\mathrm{pix}}^2
        \right] 
       &=\E\!\left[
        \|\widehat V_{\mathrm{FM},N}-V_{\mathrm{pf}}\|_{\mathrm{pix}}^2 - \|\widehat V_{\mathrm{VP},N}-V_{\mathrm{pf}}\|_{\mathrm{pix}}^2
        \right],
    \end{aligned}
\end{equation}
where all fields are evaluated at $(t, \widetilde X_t)$. The conditional label variance cancels in the expected difference, although it remains in each individual residual mean. The identity also holds after averaging over training randomness. Positive differences therefore favor VP-DSM in common reference field risk. 

\paragraph{Uncertainty.} Let $\widehat d_{j, N}$ denote the mean paired FM-minus-VP residual difference from repetition $j$, using that repetition's fitted fields and clocks. Let $\overline d_N$ and $s_N$ be the mean and sample standard deviation across $J$ repetitions. The approximate simultaneous $95\%$ interval is $\overline d_N \ \pm \ t_{J - 1, \, 1-0.05/(2\cdot3)}\frac{s_N}{\sqrt{J}}.$ The Bonferroni adjustment covers the three sample sizes separately within each dataset. The intervals are conditional on the fixed training and test image pools and include variation from the sampled subsets, training, and evaluation.

\end{document}